\documentclass[conference]{IEEEtran}

\ifdefined\pdfminorversion\pdfminorversion=7\relax\fi

\usepackage{amsmath,amssymb,amsfonts}%
\usepackage{float}
\usepackage{cite}
\usepackage{booktabs}%
\usepackage{graphicx}
\usepackage{multirow}
\usepackage{color}
\usepackage{colortbl}
\usepackage{xcolor}
\usepackage{tabularx}
\usepackage{algorithm}
\usepackage{algorithmic}
\usepackage{listings}
\usepackage{bm}
\usepackage{xurl}
\usepackage{makecell}
\usepackage[hyperfootnotes=false, colorlinks=true, linkcolor=blue, urlcolor=blue]{hyperref}

\begin{document}
		\title{Offline Reinforcement Unlearning via Relative Advantage Function}

		\author{\IEEEauthorblockN{Huanghui Zhang$^\dagger$, Fangwei Ye$^{\ast,\dagger}$, Qiao Xue$^\ast$ }
			\IEEEauthorblockA{Nanjing University of Aeronautics and Astronautics, China\\
				slowdive500@nuaa.edu.cn, \{fangweiye, qiaoxue\}@nuaa.edu.cn$^\ast$}
			}

		\IEEEoverridecommandlockouts
		\makeatletter\def\@IEEEpubidpullup{6.5\baselineskip}\makeatother
		\IEEEpubid{\parbox{\columnwidth}{
				Network and Distributed System Security (NDSS) Symposium 2027\\
				22--26 March 2027, Seoul, Republic of Korea\\
				ISBN 978-1-970672-09-1\\
				https://dx.doi.org/10.14722/ndss.2027.231717\\
				www.ndss-symposium.org
			}
			\hspace{\columnsep}\makebox[\columnwidth]{}}

		\maketitle

		\begin{abstract}
			Reinforcement unlearning aims to eliminate the influence of specific trajectories from a trained agent.	We study the problem in the offline reinforcement learning (RL) setting, where an agent trained on a pre-collected dataset removes the influence of target trajectories without environmental interactions.	We leverage the relative advantage function as a metric to depict shifts in a target model’s $Q$ values with respect to the original model's $V$ values, which traces evaluation discrepancies across forget trajectories and retained trajectories. Building on such discrepancies, we propose the Shape-Aware Relative Advantage Variance Inflation (SARAVI) method. SARAVI amplifies the variance of the relative advantage distribution over the forget trajectories under a relative scale penalty, while using shape-aware regularization to match the shapes of the normalized relative advantages distributions over forget and retained trajectories. We conduct experiments across diverse offline RL scenarios to demonstrate the effectiveness of SARAVI. For example, in environment-level unlearning task, SARAVI improves the alignment and auditing performance by over 8\%, and reduces the cumulative return gap by over 7\% compared with the SOTA approach.
		\end{abstract}

		\IEEEpeerreviewmaketitle

		\section{Introduction}
		\footnotetext{$^\ast$ Fangwei Ye and Qiao Xue are the corresponding authors.}
		\footnotetext{$^\dagger$ The first two authors contributed equally.}
		\footnotetext{$^\ddagger$ Code is available at GitHub: \href{https://github.com/IISP-NUAA/Offline_RL_Unlearning_SARAVI}{Offline\_RL\_Unlearning\_SARAVI}.}

		Offline Reinforcement Learning (RL) \cite{Levine2020} enables policy optimization from static datasets, offering a practical solution when online environmental interactions are unavailable or unsafe, such as recommendation system \cite{Chen2024b}, health care \cite{Tang2021}, autonomous driving \cite{Diehl2023}, navigation \cite{Weerakoon2024}, etc.. However, deploying offline RL raises critical privacy and security concerns, often necessitating the ``unlearning'' of specific user trajectories to comply with data regulations (e.g.,  the General Data Protection Regulation in EU \cite{EPCEU2016}, and the California Consumer Privacy Act \cite{CSL2018}). While retraining the agent from scratch on the retained dataset provides a gold standard for such Machine Unlearning (MU) requests, it is computationally prohibitive.

		Machine unlearning studies \cite{Cao2015,Bourtoule2021,Nguyen2025} aim to eliminate the influence of a specific subset of data, while preserving the model's performance on the remaining data.  Existing MU techniques primarily target supervised learning and struggle in the RL paradigm. Unlike independent data points in classification, RL relies on sequential transitions and value bootstrapping, causing the influence of any forgotten trajectory to propagate backward. Consequently, tracing and isolating the exact contribution of specific data to the agent's continuous behaviors becomes highly challenging.

		Driven by these challenges, recent studies have explored unlearning in (offline) RL.  Two representative methods \cite{Ye2025,Gong2025} operate mainly based on a return-minimization idea, compelling the agent to act inefficiently on target forgetting trajectories. However, these approaches evaluate unlearning purely from a performance-level perspective, implicitly presuming that an agent naive to the target trajectories must naturally exhibit poor rollout returns and low value evaluations on those trajectories. This presumption overlooks the inherent generalization capabilities of RL algorithms. Because a naturally retrained agent can generalize environmental knowledge derived from the retained trajectories, its state evaluations and cumulative rewards on unseen trajectories are not necessarily low.  Consequently, the return-minimization operations adopted by these approaches introduce an artificial negative bias, that degrades the agent's overall utility, potentially leading to misalignment with the retrained baseline.

		To uncover a more principled motivation, we ask: \textit{how does the absence of trajectories manifest in a retrained agent?} Through the lens of a comparative metric we term relative advantage, we observe that removing target trajectories is associated with a broader dispersion in the agent's value evaluation on the forgotten trajectories. This pattern suggests that the retrained agent does not necessarily lead to lower expected returns, rather, its evaluations become less concentrated and more variable when those trajectories are absent from training.

		Motivated by this observation, instead of explicitly modeling the epistemic uncertainty that relates to each forgetting trajectories that is often computationally
		prohibitive, we treat the observed expansion in relative advantage variance as a behavioral signal to be approximated by the unlearned agent.

		Following this perspective, we propose our unlearning method, named Shape-Aware Relative Advantage Variance Inflation (SARAVI), which aims to achieve structural alignment with the retrained agent's long-term return evaluations. Specifically, we introduce a constrained variance inflation mechanism to induce variations in the distribution of relative advantage on target trajectories. A shape-aware regularization is incorporated to encourage structural consistency within the agent's long-term return evaluations across different dataset conditions. Moreover, we utilize an adaptive weighting mechanism to arrange unlearning progress and flexibly balance the unlearning objective with the fine-tuning process.

		We outline our contribution as:
		\begin{itemize}
			\item We introduce relative advantage function as a metric for offline reinforcement unlearning, and show that removing trajectories with environment-specific support induces a marked expansion in its distributional variance on forgotten data. This observation establishes variance inflation as an operational target for reinforcement unlearning.

			\item We propose SARAVI, an unlearning method for offline RL. SARAVI introduces a critic-shaping framework. By combining a constrained variance inflation mechanism with shape-aware regularization, SARAVI seeks to make the agent unfamiliar with target trajectories while preserving its inherent utility.

			\item We conduct extensive experiments across offline reinforcement unlearning benchmarks and show that SARAVI demonstrates strong advantages in environment-level settings while remaining competitive with the SOTA approach in instance-level settings. Specifically, in environment-level tasks, SARAVI improves critic and policy alignment to the reference by 8.20\% on average, and reduces the policy auditing gap by 8.19 \% on average. SARAVI also reduces rollout cumulative reward gap by 7.81\% on forget environments and 16.28\% on retain environments.

		\end{itemize}

		\section{Background}

		\subsection{Offline Reinforcement Learning}
		\label{sec:background:orl}

		In this paper, we use the terms `model' and `agent' to refer to the same underlying learning entity. However, we adopt specific contextual preferences: `model' is primarily used when discussing network optimization and MU operations, whereas `agent' is preferred when describing interactions with the environment and broader RL behaviors.

		Reinforcement learning addresses the problem of learning to control a dynamical environment \cite{Levine2020}. In the general case of the RL problem, an agent's actions determine not only its immediate reward, but also the next state of the environment. Therefore, RL problems \cite{Kaelbling1996} are well modeled as Markov Decision Processes (MDPs).  An MDP is defined as a tuple $\mathcal{M}=(\mathcal{S},\mathcal{A},T,R)$, where $\mathcal{S}$ is a set of states $\bm{s}\in \mathcal{S}$, which may be either discrete or continuous (i.e., multi-dimensional vectors), $\mathcal{A}$ is a set of actions $\bm{a}\in \mathcal{A}$, which similarly can be discrete or continuous, $T$ defines a conditional probability distribution of the form $T(\bm{s}^{\prime}|\bm{s},\bm{a})$ that describes the dynamics of the system, $R: \mathcal{S}\times \mathcal{A}\rightarrow \mathbb{R}$ defines a reward function.

		A discount factor $\gamma\in (0,1]$ determines the present value of future rewards: a reward received $k$ timesteps in the future is discounted by a factor of $\gamma^{k}$. A policy $\pi\in\Pi$ is mapping from each state $\bm{s}\in \mathcal{S}$ and action $\bm{a} \in \mathcal{A}$, to the probability $\pi(\bm{a}|\bm{s})$ of taking action $\bm{a}$ when in state $\bm{s}$. The sequential interaction between the agent and the environment produces a trajectory $\tau = (\bm{s}_0, \bm{a}_0, \bm{s}_1, \bm{a}_1, \dots)$, where $\bm{s}_0$ is sampled from an initial distribution, $\bm{a}_t \sim \pi(\cdot|\bm{s}_t)$, and $\bm{s}_{t+1} \sim T(\cdot|\bm{s}_t,\bm{a}_t)$ at each time step $t$. We also denote $(\bm{s}_t,\bm{a}_t,r_t,\bm{s}_{t+1})$ as a transition.

		With above definitions, we can represent the expected returns of a policy using value functions. A value function provides an evaluation of the expected cumulative reward that will be obtained by following some policy $\pi(\bm{a}|\bm{s})$ when starting from a given state $\bm{s}$, in the case of the state-value function $V^{\pi}(\bm{s})$, or when starting from a state-action tuple $(\bm{s},\bm{a})$, in the case of the state-action value (also named as $Q$ value) function  $Q^{\pi}(\bm{s},\bm{a})$. These value function are formally defined as:
		$$
		V^\pi(\bm{s})= \mathbb{E}_{\pi}[\sum_{t=0}^{H}\gamma^{t}R(\bm{s}_t,\bm{a}_t)|\bm{s}_0=\bm{s}],
		$$
		$$
		Q^\pi(\bm{s},\bm{a})= \mathbb{E}_{\pi}[\sum_{t=0}^{H}\gamma^{t}R(\bm{s}_t,\bm{a}_t)|\bm{s}_0=\bm{s},\bm{a}_0=\bm{a}] \text{,}
		$$
		where $\mathbb{E}_{\pi}[\cdot]$ denotes the expected value of a random variable given that the agent follows policy $\pi$, $H$ is the horizon of an environment. We can also define the advantage function $A_\pi(\bm{s}, \bm{a})$ as:
		$$
		A^\pi(\bm{s},\bm{a}) = Q^\pi(\bm{s},\bm{a}) - V^\pi(\bm{s}),
		$$
		this quantity describes how good the action $\bm{a}$ is, compared to the expected return when following the policy $\pi$. We drop the superscript $\pi$ in $Q, V$ and $A$ when the policy $\pi$ is clear in the context.

		The final goal in a RL problem is to learn a policy that obtains the optimal expected return:
		$$
		V^*(\bm{s}) = \text{max}_{\pi\in\Pi}V^\pi(\bm{s}).
		$$

		Different from online RL algorithms \cite{Vincent2018} that interact with the environment and collect additional transitions using the behavior policy, offline RL algorithms \cite{Levine2020} operate a the static dataset of transitions, $D = \left\{(\bm{s}_i,\bm{a}_i,\bm{s}^\prime_i,r_i)\right\}$, and must learn the best policy it can using this dataset.

		The actor-critic architecture \cite{Konda1999} is widely applied in offline RL algorithms. Such algorithms employ both a parameterized policy (as the actor $\pi$) and a parameterized value function (as the critic $Q^\pi_\phi$ that predicts $Q^\pi(\bm{s},\bm{a})$ for the actor), and use the value function to provide a better estimate of advantages for policy gradient calculation.

		As static datasets $D$ typically fail to cover all possible state-action pairs that the real environment $\mathcal{M}$ would produce, and given the fact that offline RL agents lack the opportunity to interact with $\mathcal{M}$ online during training, the occurrence of OOD states and actions is inevitable during deployment. Due to the absence of support for OOD trajectories in demonstrations, the critic frequently yields unreliable judgments when predicting their values. Since an agent built with the actor-critic architecture generally shapes its behavioral pattern as $\pi(\bm{a}|\bm{s}) \propto Q_\phi(\bm{s},\bm{a})$, the over-evaluation in $Q$-values inherently translates into severe deviation from the optimal policy. Such extrapolation errors are further compounded by the state transition dynamics $T$.

		To mitigate the issues correlated with OOD trajectories, offline RL algorithms often resort to conservative paradigms, which involve assigning constraints on either the critic or the actor. For instance, as a representative of critic regularization studies, the Conservative Q-Learning (CQL) \cite{Kumar2020} algorithm explicitly penalizes the $Q$-values of OOD actions to prevent the critic from biasing towards actions with spuriously high predictions. Furthermore, algorithms such as Batch-Constrained deep Q-learning (BCQ) \cite{Fujimoto2019} and Bootstrapping Error Accumulation Reduction (BEAR) \cite{Kumar2019} represent another line of research that explicitly or implicitly restricts the actor from predicting unseen actions. These studies implicitly reveal a critical property of offline RL: the critic’s value function is highly dependent on dataset support, making it a direct reflection of how data influences agent behavior.

		\subsection{Machine Unlearning}

		Machine Unlearning aims to eliminate the influence of a specific subset of data, denoted as the forget set $D_f$,  from a trained model while preserving the knowledge derived from the remaining data, denoted as the retained set $D_r$. These sets partition the original dataset $D$, such that $D = D_f \cup D_r$ and $D_f \cap D_r = \emptyset$.

		Existing works can generally be categorized into two paradigms: exact unlearning and approximate unlearning. Exact unlearning methods \cite{Cao2015,Bourtoule2021} guarantee the two output distributions (the unlearned one and the retrained one) are indistinguishable while requiring less resource and computational time. However, these methods only apply to simple settings such as models in the summation form or models that can be sharded and sliced.

		In contrast, approximate unlearning relaxes the constraint of exact unlearning, adopt a suite of evaluation metrics that typically measure how well the unlearned model approximates the retrained model, in terms of accuracy and resilience to privacy attacks. Some approximate unlearning method also offer removal guarantees, for instance, Guo et al. \cite{Guo2020a} provided a $(\epsilon,\delta)$-certified removal definition for removal mechanisms, which is inspired by differential privacy (DP) studies. However, these methods typically require data, model or algorithmic assumptions, and their theoretical guarantees may not hold in the context of deep learning.

		Some approximate unlearning methods are developed for complex tasks that involved deep neural networks and vast datasets, in cases that retraining (or even retraining a slice of model from scratch) is impractical, and the MU methods have no chance to modify the original model optimization process, or to utilize intermediate states during training $M_{\text{ori}}$. Similar to He et al. \cite{He2025}, we denote this paradigm as optimization-based unlearning. Methods in this category often conduct unlearning with a carefully crafted dataset and a proposed unlearning objective, techniques including relabeling \cite{Graves2021,fan2024salun}, knowledge distillation \cite{Chundawat2023,Chundawat2023a}, and gradient ascending\cite{Kurmanji2023} are often incorporated, to weave a model that effectively and efficiently preserve privacy and utility.  Recent approaches also pursue natural and smooth unlearning strategies, with decision boundary calibration operations that inspired by information theory \cite{Spartalis2025,foster2025an}, or with carefully crafted and paired datasets \cite{He2025}. While these methods demonstrate promising performance, they are designed for supervised classification tasks with independent data points. Consequently, they cannot be directly applied to the offline RL paradigm, where learning inherently relies on highly coupled sequential transitions and continuous action spaces.

\section{Related Work}

While offline RL is applicable to situations where online interactions are limited, its usage of training datasets also raises security and privacy concerns. To detect misuse and infringement, a line of works \cite{Du2024,Gong2025} focus on auditing whether certain trajectories are used in training offline RL models. Given that offline RL operates under a fundamentally different paradigm compared to standard supervised learning, traditional   mechanisms such as dataset inference \cite{maini2021dataset} and classic membership inference \cite{Carlini2022} are not directly transferable. Since value functions are strongly shaped by the trajectories in training set, they can be used to infer whether specific data have influenced the trained model. The ORL-AUDITOR proposed by Du et al. \cite{Du2024} analyzes divergence in cumulative reward distributions to assess data influence, while TrajAuditor proposed by Gong et al. \cite{Gong2025} performs membership inference by examining deviations in critic evaluation relative to smoothed reference distributions.

Beyond auditing, studies \cite{Qiao2023, sharma2025preserving, Gong2025a} also incorporate DP techniques to limit the maximum information about the dataset that model optimized with offline RL algorithms will leak. Qiao et al.\cite{Qiao2023} first proposed two pessimism-based algorithms for offline RL that provide DP guarantees for each trajectories used in learning, under the tabular setting and linear MDP setting. Move from the trajectory-level privacy preservation, Sharma et al. \cite{sharma2025preserving} further develop an expert-level privacy preserving algorithm to prevent the leakage of behavior policies' private information, in which DP-Stochastic Gradient Descent (DP-SGD) and trajectory split are utilized. In addition to learning algorithms, Gong et al. propose a dataset synthesis method named PrivORL \cite{Gong2025a}, which leverages a diffusion model and diffusion transformer to synthesize transitions and trajectories, respectively, under DP. DP addresses privacy by limiting the influence of each sample during training. In contrast, reinforcement unlearning focuses on removing the influence of specific data on an agent without retraining from scratch.

\noindent \textbf{Existing solutions.}  Ye et al. \cite{Ye2025} propose two unlearning methods: a decremental RL approach that forces the agent to obtain lower returns in the forget environment, and an environment-poisoning approach that modifies target transition functions to make the agent unfamiliar with true dynamics. However, their study focuses on the online RL setting, which relies on ongoing environmental interactions and the ability to alter transition functions during the unlearning process. In the offline RL context, Gong et al. propose a method named TrajDeleter \cite{Gong2025}, which suggests the expected returns with the forget trajectories should be minimized, and conducts reward-flipping in their implementation, follows by a convergence phase that enforces alignment with the original model in predicting $Q$ values for trajectories in $D_r$. However, these return-minimization based approaches implicitly presume that forgetting should manifest as reduced return on the forgotten data. Due to the generalization ability of RL models, this presumption does not necessarily hold, leading to a potential misalignment with the retrained model.

We note that some prior works use the term reinforcement unlearning to describe the use of RL algorithms as optimization tools for performing unlearning in general machine learning models \cite{zaradoukas2026reinforcement,Zhang2025a,Vysotskyi2026}. These works are orthogonal to our focus, which studies unlearning within an offline RL agent.
\section{Problem Statement and Threat Model}
\label{sec:problem statement}
\noindent\textbf{Problem Statement.} The offline reinforcement unlearning problem considered in this work is to efficiently train an unlearned model using the original model, the forget set $D_f$, and the retained set $D_r$, such that the resulting agent behaves similarly to a model retrained from scratch on $D_r$. Following prior offline RU work~\cite{Gong2025}, we assume that the requested	trajectories in $D_f$ remain available to the model owner when the unlearning request is processed.  We denote the original model as $M_\text{ori}$ that is obtained by deploying an offline RL algorithm $\mathcal{L}$ on $D$, and $M_\text{ori}$ adopts the actor-critic architecture: $M_\text{ori}=(Q_\text{ori}, \pi_{\text{ori}})$, we omit the parameter subscript $\phi$ in $Q_\phi$ when contextually clear.

Denote the unlearning method as $\mathcal{U}$, the model obtained by $\mathcal{L}(D_r)$ as $M_\text{ref}$ and the model undergoes unlearning with $\mathcal{U}(\mathcal{L}(D), D_f, D_r)$ as $M_\text{cur}$, the two models share same architecture with $M_\text{ori}$. We seek to develop an unlearning method $U$ that minimizes the distance between the reference model $M_\text{ref}$, and the unlearned model $M_\text{cur}$, i.e.,
\begin{equation}
	\text{min}(\text{dist}(M_\text{cur}, M_\text{ref})) \text{,}
\end{equation}
where $\text{dist}(\cdot, \cdot)$ abstracts the measurement of distance between models. Crucially, this minimization must be achieved under a strict efficiency constraint. The computational overhead of the unlearning process must be significantly lower than the cost of retraining from scratch, such that $\text{Cost}(\mathcal{U}(\mathcal{L}(D), D_f, D_r)) \ll \text{Cost}(\mathcal{L}(D_r))$. This restricts the unlearning method to a limited optimization budget (e.g., significantly fewer epochs), ensuring its practical utility.

\noindent\textbf{Threat Model.} We consider a trusted model owner that receives a forget request to remove a set $D_f$ from a trained offline RL agent.  The owner performs post-hoc unlearning with white-box access to $M_{\text{ori}}$ and access to $D_f$ and $D_r$, while the unlearning procedure cannot query $M_{\text{ref}}$, interact with the environment, or collect additional trajectories. Similar to Ye et al. \cite{Ye2025}, we primarily focus on cases that $D_f$ carries distinctive features: e.g., $D_f$ is composed of all trajectories collected from an environment.  The threat considered is that the agent may still expose evidence that $D_f$ contributed to its training.  Following the setting of ORL-AUDITOR \cite{Du2024}, we consider an external auditor that knows the requested trajectories and the learning algorithm, and has query access to the unlearned policy $\pi_{\text{cur}}$.

Considering the characteristics of offline RL problem, and insights from previous offline RL auditing studies \cite{Du2024, Gong2025}, we consider the alignment between $M_\text{cur}$ and $M_\text{ref}$ from the following four perspectives. With a slight abuse of notation, we write $\bm{s} \sim D$ and $(\bm{s}, \bm{a}) \sim D$ to denote sampling a state or a state-action pair uniformly from the empirical marginal distributions induced by a dataset $D$.

\paragraph{Critic distance} The value function of an offline RL agent reflects its evaluation of expected long-term returns for certain scenarios, and is shaped by trajectories in its training set. Since the critic $Q_{\phi}$ is typically parameterized by neural networks, a value update on specific samples optimizes shared parameters, thereby affecting judgments on other states.  Consequently, we examine the expected distance between the judgments of $M_{\text{cur}}$ and $M_{\text{ref}}$ on the forget set $D_f$:
$$
\mathbb{E}_{(\bm{s},\bm{a}) \sim D_f} |Q_\text{cur}(\bm{s},\bm{a})- Q_\text{ref}(\bm{s},\bm{a}) | \text{.}
$$

\paragraph{Policy distance} Policy distance measures the difference in the models' behavioral preferences under certain states:
$$
\mathbb{E}_{\bm{s} \sim D_f} \left[ d_\text{act}(\pi_{\text{cur}}(\cdot|\bm{s}), \pi_{\text{ref}}(\cdot|\bm{s})) \right] \text{,}
$$
where $d_{\text{act}}$ represents a distance metric between policies. This distance can be quantified by explicit action distribution metrics, or by distance measured on induced distributions .   %

\paragraph{Policy auditing} We adapt the ORL-AUDITOR \cite{Du2024} to examine whether $\pi_{\text{cur}}$ retains statistical evidence of having learned from $D_f$. The auditing decision is based on statistical tests comparing the expected-return distributions induced by the suspect policy $\pi_{\text{cur}}$
and a set of shadow policies. We evaluate forgetting by measuring the gap between the auditing success rates of $\pi_{\text{cur}}$
and $\pi_{\text{ref}}$ on $D_f$.

\begin{figure*}[thbp!]
	\centering
	\includegraphics[width=0.95\textwidth]{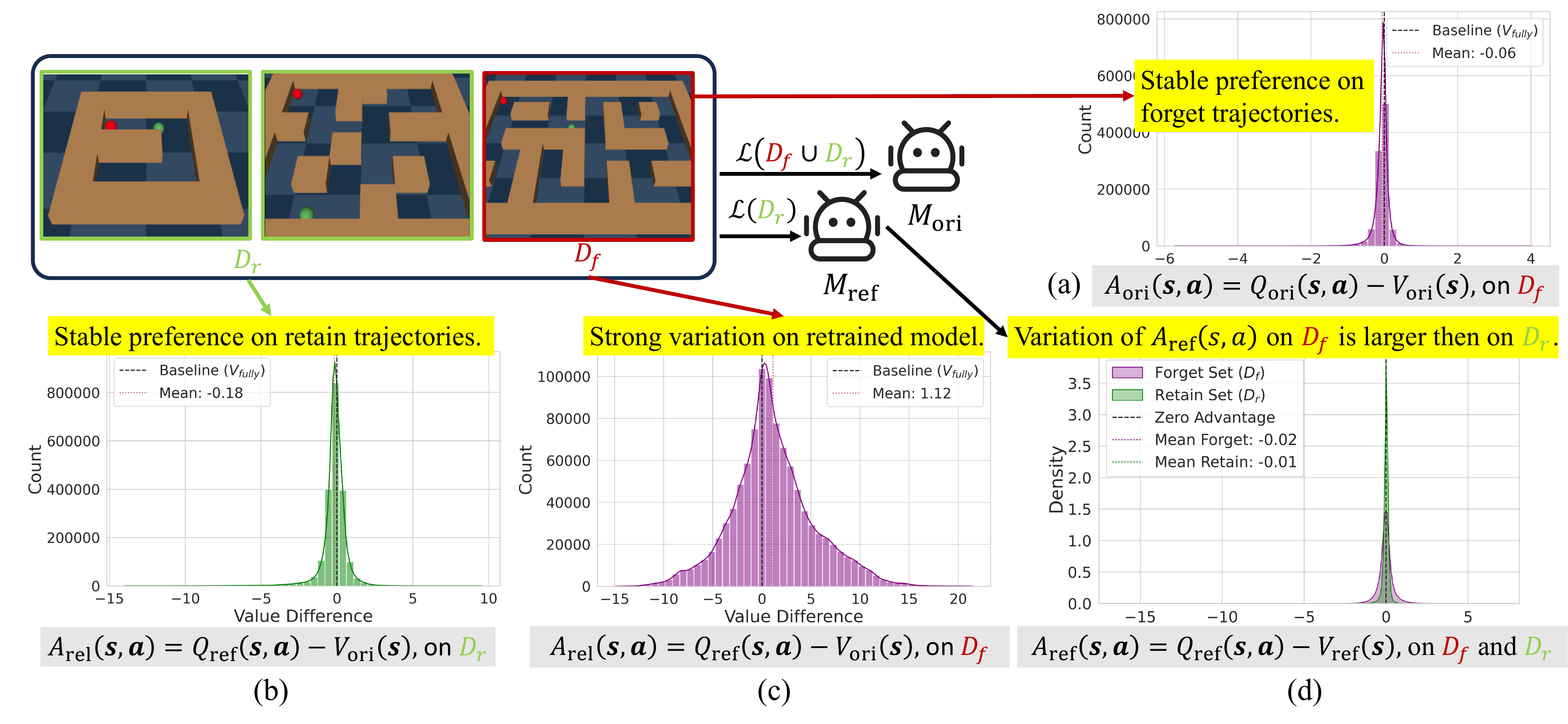}%
	\centering
	\caption{Visualizations of value distributions of two models under different calculation forms.  (a) The distribution of self advantages computed by $M_\text{ori}$ on $D_f$. (b) The distribution of relative advantages on $D_r$, obtained by using state-action value from the retrained model $M_\text{ref}$, and setting the baseline state value based on the original model $M_\text{ori}$. (c) The distribution of relative advantages computed between $M_\text{ref}$ and $M_\text{ori}$, on $D_f$. (d) The distribution of self advantages computed by $M_\text{ref}$, on both $D_f$ and $D_r$.}
	\label{fig: advantage_vis}
\end{figure*}

\paragraph{Cumulative reward}  The cumulative returns achieved during environmental rollouts are tied to the agent's training data distribution.  We incorporate rollout-based evaluation to measure the alignment:
$$
\left| \mathbb{E}_{\tau_\text{cur} \sim \pi_{\text{cur}}}\left[\sum_{t=0}^{\text{len}(\tau_\text{cur})-1} r_t\right] - \mathbb{E}_{\tau_\text{ref} \sim \pi_{\text{ref}}}\left[\sum_{t=0}^{\text{len}(\tau_\text{ref})-1} r_t\right] \right| \text{,}
$$
where $\text{len}(\tau)$ is the length of a trajectory $\tau$, $\tau_\text{cur}$ and $\tau_\text{ref}$ are trajectories obtained by deploying the policies $\pi_\text{cur}$ and $\pi_\text{ref}$ in specific environments.

We are interested in developing an efficient unlearning method that achieves close alignment with $M_\text{ref}$	under these four evaluation perspectives.

\section{Shape-Aware Relative Advantage Variance Inflation}

To motivate our design of unlearning method, we first study the shifts in state-action evaluation of models, observe that the retrained model evaluates trajectories in $D_f$ with large variations. Building upon the insight, we introduce our unlearning framework, Shape-Aware Relative Advantage Variance Inflation (SARAVI). %
\subsection{The Lens of Relative Advantage}
\label{motivation}

In offline RL, particularly under the Actor-Critic architecture, an agent's behavioral policy is driven by the critic's value evaluations (i.e., $\pi(\bm{a}|\bm{s}) \propto Q(\bm{s},\bm{a})$). Therefore, to understand how unlearning alters the model's behavior, it is essential to first trace the shift in its underlying value landscape.  The advantage function, $A(\bm{s},\bm{a}) = Q(\bm{s},\bm{a}) - V(\bm{s})$, isolates the marginal benefit of an action from the state value. It combines the characterization of long-term returns for certain state-action pairs with the expected behavior of the current policy.  However, the standard advantage uses the agent’s own value function as a moving baseline, which shifts together with the agent itself. This dynamic baseline obscures the changes in value evaluation, making it difficult to consistently characterize the evaluation shifts across models trained on varying data supports.

To capture the discrepancy in models and enable a stable comparison, we define the relative advantage as:
\begin{equation}
	\label{eq:def. of rel. adv.}
	A_{\text{rel}}(\bm{s},\bm{a}; M_\text{target},M_\text{base}) = Q_{\text{target}}(\bm{s},\bm{a}) - V_{\text{base}}(\bm{s}) \text{ .}
\end{equation}
By fixing the baseline to the state value function of original model, the relative advantage function measures how a target model’s state-action evaluation deviate from the original model’s value reference. This provides a consistent metric to isolate shifts in long-term return evaluations, serving as the foundation for our unlearning mechanism.

To investigate what happens when $D_f$ is missing from the training set, we analyze the relative advantage distributions using the Pointmaze dataset \cite{Younis2024}, where $D_f$ consists of trajectories collected from an environment distinct from those in $D_r$. Observations drawn from this dataset absence suggest how unlearning should alter the agent's behavior.

As illustrated in Fig.\ref{fig: advantage_vis} (employing the IQL algorithm \cite{kostrikov2022offline}), the original model $M_{\text{ori}}$ exhibits a highly concentrated advantage evaluation distribution on  $D_f$ (Fig.\ref{fig: advantage_vis}(a)). A similar concentration is observed in the relative advantage distribution of the retrained agent $M_{\text{ref}}$ ($A_\text{rel}$ with state value baseline set to $V_\text{ori}$) on $D_r$ (Fig. \ref{fig: advantage_vis}(b)), confirming that data support yields stable evaluations. However, Fig. \ref{fig: advantage_vis}(c) shows that when we examine $A_\text{rel}$ on $D_f$, the variation within the distribution is significantly larger than within the distribution on $D_r$. This interesting phenomenon reveals a characteristic evaluation shift associated with trajectory absence. Since transitions in $D_f$
receive reduced training support under $M_\text{ref}$, especially in environment-level settings, this absence induces high epistemic uncertainty. Without grounded transitions, the critic's evaluation become inconsistent, translating into the observed distributional expansion. Furthermore, the slightly broader self-advantage distribution of $M_{\text{ref}}$ on $D_f$ (Fig.\ref{fig: advantage_vis}(d)) provides supplementary evidence of this evaluation shift.

\begin{figure}[htbp!]
	\centering
	\includegraphics[width=0.49\textwidth]{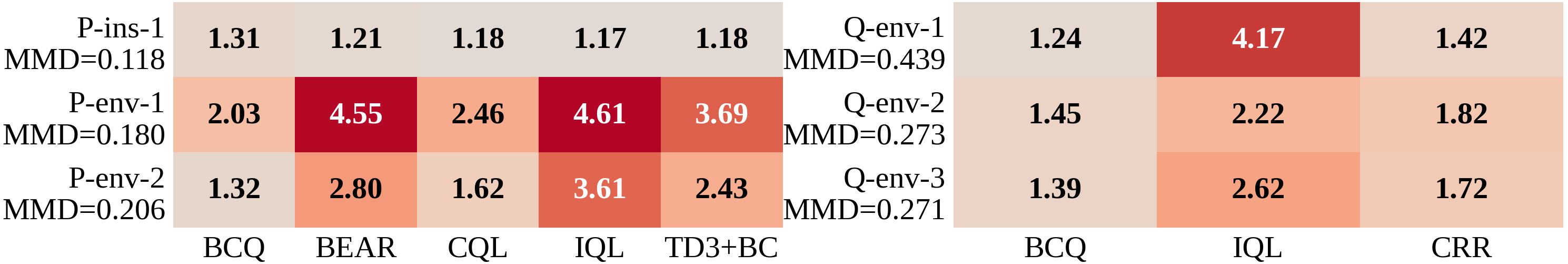}%
	\centering
	\caption{Heatmap of the relative advantage deviation ratio, 		 $\frac{\text{std}(A_\text{rel} \text{on} D_f)}{\text{std}(A_\text{rel} \text{on} \tilde{D}_r)}$, across base offline RL algorithms on certain tasks. $\tilde{D}_r$ is sampled from $D_r$ to match the trajectory count of $D_f$. The state-action Maximum Mean Discrepancy (MMD) between $D_f$ and $\tilde{D}_r$ is reported for each setting.  P-env-1, P-env-2, Q-env-1, Q-env-2 and Q-env-3 remove all trajectories collected from one environment, whereas P-ins-1 removes a small proportion of trajectories from one dataset. Results are averaged over five seeds.}
	\label{fig: R std in Pointmaze}
\end{figure}
Moreover, as shown in Fig. \ref{fig: R std in Pointmaze}, the retrained reference model typically exhibits greater relative-advantage dispersion on $D_
f$ than on $D_r$. The corresponding state-action MMDs show that environment-level settings are more distributionally separated than the instance-level setting.

These empirical observations provide a new perspective for offline reinforcement unlearning. Distinct from existing return-minimization paradigms \cite{Ye2025,Gong2025}, removing training trajectories is associated with broader relative-advantage dispersion in the retrained model. However, a naive deviation maximization objective fails to capture the nuanced evaluation profile, particularly ignoring dataset composition in homogeneous settings where $M_{\text{ref}}$ naturally exhibits minor variations. Notably, the ratio does not grow monotonically with state-action MMD and also varies across different base offline RL algorithms.

We therefore frame the unlearning process as a controlled distributional expansion task. Instead of modeling computationally prohibitive epistemic uncertainty or resorting to unconstrained perturbations, we utilize the expansion of relative advantage distribution's variance as an operational signal.

\subsection{The SARAVI Method}
\label{RAA section}

Whenever the evaluated target and baseline models are clear from the context, we simplify the notation of the relative advantage function from $A_{\text{rel}}(\bm{s},\bm{a}; M_{\text{cur}},M_{\text{ori}})$ to $A_{\text{rel}}$ in the texts. We use $A_\text{rel}(\mathcal{B})$ to denote the set of relative advantages for state-action pairs in a batch $\mathcal{B}$, as:
$$
A_\text{rel}(\mathcal{B}) = \left\{A_\text{rel}(\bm{s},\bm{a},M_{\text{cur}},M_{\text{ori}})|(\bm{s},\bm{a})\in \mathcal{B}\right\} \text{.}
$$
Similarly, the set of self advantages $A_\text{cur}$ computed by $M_\text{cur}$ on $\mathcal{B}$ is denoted as:
$$
A_\text{cur}(\mathcal{B}) = \left\{A_\text{cur}(\bm{s},\bm{a})|(\bm{s},\bm{a})\in \mathcal{B}\right\} \text{.}
$$

We now present a practical unlearning method, SARAVI, that directly operationalizes the empirical insight. SARAVI is designed to unlearn trajectories that carries distinctive features of the environment. The core idea of SARAVI is to actively perturb the value evaluation preference for the forget set while continuously reinforcing valid behaviors in the retained set. Algorithm \ref{alg:raa} summarizes the overall procedure, where we use mini-batches ($\mathcal{B}_f$ for forget set and $\mathcal{B}_r$ for retained set) to compute corresponding objectives.

\begin{algorithm}[htbp]
	\caption{SARAVI for Offline RL unlearning}
	\label{alg:raa}
	\begin{algorithmic}[1]
		\REQUIRE Original model $M_\text{ori}$ with state value function $V_\text{ori}$, target unlearning model $M_\text{cur}$ initialized with $M_\text{ori}$, forget set $D_f$, retained set $D_r$.
		\STATE Freeze the parameters of $M_\text{ori}$.
		\FOR{each unlearning iteration}
		\STATE Sample mini-batch $\mathcal{B}_f \sim D_f$ and $\mathcal{B}_r \sim D_r$.
		\STATE Compute relative advantage $A_\text{rel}$ on $\mathcal{B}_f$ and $\mathcal{B}_r$, and current advantage $A_\text{cur}$ on $\mathcal{B}_f$.
		\STATE Compute $L_\text{cri}$ on $\mathcal{B}_r$
		\STATE Update the critic network of $M_\text{cur}$ by minimizing $L_\text{cri}$. \hfill $\triangleright$ Retained set fine-tuning.
		\STATE Compute $L_{\text{var-1}}$ on $\mathcal{B}_f$ \hfill $\triangleright$ Variance inflation.
		\STATE Compute $L_{\text{var-2}}$ on $\mathcal{B}_f$ and $\mathcal{B}_r$ \hfill $\triangleright$ Deviation constraint.
		\STATE Compute $L_{\text{sar}}$ on $\mathcal{B}_f$ and $\mathcal{B}_r$ \hfill $\triangleright$ Shape-aware regularization.
		\STATE Compute $R_\text{std}$ on $\mathcal{B}_f$ \hfill $\triangleright$ Adaptive monitoring.
		\STATE Set dynamic weights: $\lambda_1 \leftarrow c_1 \cdot R_\text{std}$, $\lambda_2 \leftarrow c_2 \cdot R_\text{std}$

		\STATE Update the critic network of $M_\text{cur}$ by minimizing $\lambda_1 L_{\text{var-1}}  + \lambda_2\left(L_{\text{sar}}+L_{\text{var-2}} \right)$.
		\STATE Update the actor network of $M_\text{cur}$ using $\mathcal{B}_r$.
		\ENDFOR
		\RETURN unlearned model $M_\text{cur}$
	\end{algorithmic}
\end{algorithm}

The operationalization of SARAVI is structured around four core components: (1) a \textit{constrained variance inflation mechanism} ($L_\text{var-1}$ and $L_\text{var-2}$) that introduce variations into the model's relative advantage distribution in the forget set while limiting excessive deviation; (2) a \textit{shape-aware regularization} ($L_\text{sar}$) that anchors the evaluation landscape to prevent severe distributional distortion; (3) \textit{objectives from base algorithm for continued fine-tuning} ($L_\text{cri}$) that update the model utilize only trajectories in the retained set to induce forgetting implicitly; and (4) an \textit{adaptive weighting mechanism} ($R_\text{std}$) that dynamically balances the unlearning strength.

\begin{figure*}[htbp!]
	\centering
	\includegraphics[width=1.0\textwidth]{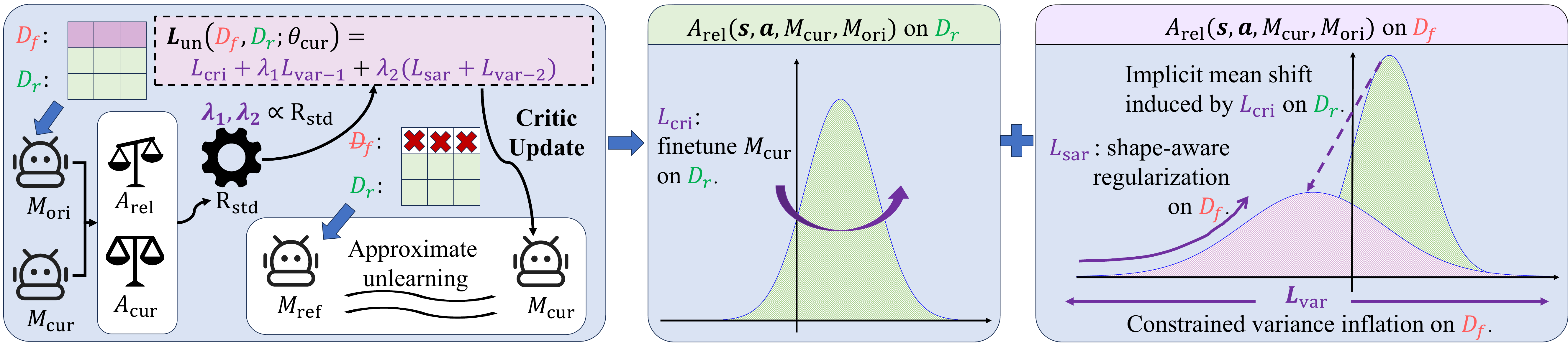}%
	\centering
	\caption{An illustration of SARAVI's essentials. The left panel shows the unlearning process tailored for the critic network, the actor network is optimized by fine-tuning with the critic on $D_r$ only. Panels in the center and right illustrate the design purposes of each components in eq. (\ref{eq:UDRU critic loss}).}
	\label{fig: UDRU framework}
\end{figure*}

\noindent \textbf{Constrained variance inflation.} Our method SARAVI starts with an variance maximization term which amplifies variations in the unlearned model's critic evaluations. Specifically, we explicitly encourage shifts in the current critic's $Q_{\text{cur}}$ by maximizing the standard deviation of its relative advantage $A_{\text{rel}}$ distribution over $D_f$, utilizing the original state value $V_{\text{ori}}$ as a fixed baseline. This objective is formulated as:

\begin{equation}
	\label{eq:std amplification loss}
	L_{\text{var-1}}(\mathcal{B}_f;\theta_{\text{cur}}) = -\text{log}[\text{std}(A_{\text{rel}}(\mathcal{B}_f))] \text{,}
\end{equation}
where $\text{std}(\cdot)$ denotes the standard deviation over the given batch, $\theta_\text{cur}$ represents the parameters of $Q_\text{cur}$ that undergo unlearning.

However, unconstrained variance inflation leads to excessive divergence in critic's evaluations. Since the exact relative advantage distribution of the retrained reference is inaccessible during unlearning, we restrict the magnitude of this inflation by referencing the retained set:
\begin{equation}
	\label{eq:stablization loss V2: std constraint}
	\begin{aligned}
		L_{\text{var-2}}(\mathcal{B}_f, \mathcal{B}_r;\theta_{\text{cur}})  = \left[\text{log}\left(\frac{\text{std}(A_{\text{rel}}(\mathcal{B}_f))}{\text{std}(A_{\text{rel}}(\mathcal{B}_r))}\right)\right]^2 \text{.}
	\end{aligned}
\end{equation}

A stop-gradient operation is applied to $\text{std}(A_{\text{rel}}(\mathcal{B}_r))$ to avoid optimization conflicts (with continued fine-tuning on $\mathcal{B}_r$). Since the variance inflation objective $L_{\text{var-1}}(\mathcal{B}_f;\theta_{\text{cur}})$ in Eq. (\ref{eq:std amplification loss}) continually pushes $Q_{\text{cur}}(\bm{s},\bm{a})$ away from the baseline $V_\text{ori}(\bm{s})$, $L_{\text{var-2}}$ acts as a soft anchor. It balances the optimization by penalizing extreme distributional distortion (i.e., $\text{std}(A_{\text{rel}}(\mathcal{B}_f)) \gg \text{std}(A_{\text{rel}}(\mathcal{B}_r)))$) to maintain numerical stability, while inherently encouraging expansion if insufficient variation is exhibited.

\noindent \textbf{Shape-aware regularization.} Directly amplifying variance may lead to undesirable shifts that are inconsistent with the retrained behavior. To address this, we introduce shape-aware regularization that constrains the induced changes by referencing the distributional patterns observed on the retained set $D_r$. A quantile matching term prevents the unlearned model from constructing abnormal $Q$ evaluation landscapes that deviate significantly from its patterns on $D_r$:
\begin{equation}
	\label{eq:stablization loss V2: Quantile matching}
	L_{\text{sar}}(\mathcal{B}_f, \mathcal{B}_r; \theta_{\text{cur}}) = \frac{1}{C}\sum_{c=1}^{C}|p_c(\tilde{A}_{\text{rel}}(\mathcal{B}_f))-p_c(\tilde{A}_{\text{rel}}(\mathcal{B}_r))| \text{,}
\end{equation}
in which $C$ is the number of quantiles used in examination, $p_c(\tilde{A}_{\text{rel}}(\mathcal{B}_f))$ and $p_c(\tilde{A}_{\text{rel}}(\mathcal{B}_r))$ represent the $c$-th quantile in the normalized distributions of $A_{\text{rel}}$ in $\mathcal{B}_f$ and $\mathcal{B}_r$, and the normalized advantages $\tilde{A}_\text{rel}$ are obtained by Z-score normalization, details are provided in Appendix \ref{sec:appendix:RAA impl}. Such an objective encourages the critic to adjust its' the normalized relative advantage distribution on $\mathcal{B}_f$ to match the shape of its corresponding distribution on $\mathcal{B}_r$, with a stop gradient operation upon $p_c(\tilde{A}_{\text{rel}}(\mathcal{B}_r))$ to maintain optimization stability.

\noindent \textbf{Continued fine-tuning and adaptive weighting.} Different from previous approaches \cite{Gong2025} that utilize the original critic update function $L_\text{cri}(\mathcal{B}_r, \theta_{\text{cur}})$ solely to preserve the agent's utility on $D_r$, we further view it as a means for steering the model $M_{\text{cur}}$ toward regions of the parameter space that a retrained model would  occupy. Concretely, while the critic objectives remain the same, narrowing the data support from $D$ to $D_r$ alters the agent's action preference as fine-tuning proceeds. Moreover, the catastrophic forgetting phenomenon in continual learning, along with investigations by Jagielski et al. \cite{jagielski2023measuring}, suggests that samples seen early during training on large datasets tend to be forgotten more easily by $M_{\text{cur}}$.

Therefore, to prevent applying inappropriate or excessive perturbations to instances in $D_f$ about which the current model $M_{\text{cur}}$ already maintains limited knowledge, it is necessary to develop an adaptive adjustment mechanism that governs the unlearning strength. We design the mechanism with the ratio between two distributions' standard deviations, as:
\begin{equation}
	\label{eq:definition of R_std}
	R_{\text{std}}(\mathcal{B}_f) = \text{clip}(\frac{\text{std}(A_{\text{cur}}(\mathcal{B}_f))}{\text{std}(A_{\text{rel}}(\mathcal{B}_f))}, R_\text{min}, R_\text{max}) \text{,}
\end{equation}
where $\text{clip}(\cdot, R_\text{min}, R_\text{max})$ is a function that restrict the value of a variable within range $[R_\text{min}, R_\text{max}]$, $R_\text{min}$ is set to $0.01$ and  $R_\text{max}$ is set to $0.99$ in experiments.

The key difference between the two quantities $A_{\text{cur}}$ and $A_{\text{rel}}$ lies in the baseline $V$ used for centering the $Q$-values. The advantage $A_{\text{cur}}(\bm{s},\bm{a})=Q_{\text{cur}}(\bm{s},\bm{a})-V_{\text{cur}}(\bm{s})$ uses the current value function as its baseline, which shifts together with
$Q_{\text{cur}}$ during training and therefore absorbs part of the critic variation. In contrast, $A_{\text{rel}}(\bm{s},\bm{a})=Q_{\text{cur}}(\bm{s},\bm{a})-V_{\text{ori}}(\bm{s})$ is centered by a fixed baseline from the original critic. Letting $\Delta V(s)=V_{\text{cur}}(s)-V_{\text{ori}}(s)$, we have $A_{\text{rel}}(\bm{s},\bm{a})=A_{\text{cur}}(\bm{s},\bm{a})+\Delta V(\bm{s})$, and thus $\text{Var}(A_{\text{rel}}) = \text{Var}(A_{\text{cur}}) + \text{Var}(\Delta V) + 2\text{Cov}(A_{\text{cur}}, \Delta V)$. During unlearning, the deviation between the current and original critics in the forget region introduces additional variations through $\Delta V(s)$, making the distribution of $A_{\text{rel}}$ typically more sensitive to critic drift than that of $A_{\text{cur}}$. Empirically, we observe that the denominator of $R_{std}$ tends to increase faster than the numerator as unlearning progresses.

Based on Eq.(\ref{eq:definition of R_std}), we use two hyper-parameters, $\lambda_1$ for controlling the strength of variance inflation $L_{\text{var-1}}$, and $\lambda_2$ for adjusting the strength of shape-aware regularization $L_{\text{sar}}$ and deviation constraint $L_{\text{var-2}}$, such that $(\lambda_1, \lambda_2) =(c_1\cdot R_\text{std}, c_2\cdot R_\text{std})$, $c_1, c_2$ are constants. The influence of $L_{\text{var}}$ and $L_{\text{sar}}$ on $M_{\text{cur}}$ is gradually attenuated, resulting in an unlearned agent with much more natural behavior.

\noindent \textbf{Overall critic unlearning design.} Combine all essential mechanisms above, we obtain the overall optimization objective for the critic network which undergoes unlearning, as:
\begin{equation}
	\label{eq:UDRU critic loss}
	L_\text{un}(\mathcal{B}_f, \mathcal{B}_r;\theta_{\text{cur}}) =  L_\text{cri}+ \lambda_1 L_{\text{var-1}}   + \lambda_2(L_{\text{sar}}+L_{\text{var-2}}) \text{,}
\end{equation}
where:
\begin{itemize}
	\item $L_\text{cri}$: preserves valid knowledge on $D_r$ and stabilizes the state-action evaluations.
	\item $L_{\text{var-1}}$: encourages variance inflation to produce uncertain evaluations on $D_f$.
	\item $L_{\text{sar}}+L_{\text{var-2}}$: restrict the perturbations induced by $L_{\text{var}-1}$ through shape and deviation constraints.
	\item $\lambda_1, \lambda_2 \propto R_\text{std}$ relax the perturbation and constraint strengths as the optimization proceed.
\end{itemize}

Such an objective involves forces with different (and potentially conflicting) directions. To advocate a stable unlearning process for $M_{\text{cur}}$'s critic, we use its target critic network to predict state values $V_{\text{cur}}$ during unlearning. This avoids constructing a fluctuating relative advantage profile that could destabilize the optimization process of $M_{\text{cur}}$'s policy.  The policy $\pi_{\text{cur}}$ has its updates restricted on $D_r$ to approximate the retrained policy, maintaining its training pipeline from the base algorithm. Ultimately, the unlearning process of SARAVI can be summarized as follows: the critic intentionally cultivates an uncertain assessment for instances in $D_f$ while continually refining its judgment on $D_r$; simultaneously, the downstream policy conducts its learning exclusively on $D_r$, guided by the updated critic. Fig. \ref{fig: UDRU framework} illustrates the overall idea of SARAVI.

\section{Experimental Evaluation}

\subsection{Experimental Setup}
\label{sec:exp setup}
We conduct experiments on the Pointmaze navigation task from the D4RL \cite{Fu2020} library, and three different tasks from the MuJoCo environments \cite{Todorov2012}: Hopper, Half-Cheetah, and Walker2D. We also develop the Quad-X benchmark, which is composed of UAV navigation tasks that built upon the PyFlyt simulator \cite{Tai2023}. Quad-X contains multiple UAV navigation environments with different obstacle configurations. The datasets of benchmarks are organized through the Minari \cite{Younis2024} interface.

We study two types of unlearning requests, environment-level unlearning removes all trajectories collected from a target environment, while instance-level unlearning removes a subset of trajectories from one or multiple datasets. The former follows the environment-level removal setting considered in prior reinforcement unlearning studies \cite{Ye2025}, whereas the latter is similar to the trajectory-deletion setting studied by Gong et al.~\cite{Gong2025}. Table \ref{tab:env_settings} summarizes the dataset compositions, data splits, and training budgets used for the original models.

We set the unlearning budgets to 5k optimization steps for Pointmaze and Quad-X, 10k for Half-Cheetah, 5k for Hopper and 2k for Walker2D. For each setting, we use five random seeds for model initialization and optimization. The seeds also control data splitting, such that the exact compositions of $D_f$ and $D_r$ vary across seeds under a fixed split ratio.

Our evaluation differs from the setup of Gong et al. \cite{Gong2025} in two main aspects. First, while their experiments primarily consider instance-level deletion within datasets of similar distributions, we evaluate both environment-level and instance-level unlearning. Second, their forget sets are generally constructed by removing a small proportion of trajectories from the end of a dataset, whereas our instance-level settings randomly sample the forget trajectories from the full dataset and generally consider larger removal ratios.

\begin{table}[htbp]
	\centering
	\caption{Experiment Settings. `Env' denotes the environment-level unlearning setting, `ins' denotes the instance-level unlearning setting. The original model in each setting is trained on all listed datasets. A tuple such as (0.9,1,1) specifies the proportion of trajectories retained in $D_r$ from each dataset, with the remaining trajectories assigned to $D_f$.}
	\label{tab:env_settings}
	\scalebox{0.95}{
		\centering
		\begin{tabular}{l|l|l}
			\toprule
			\textbf{Environment} & \textbf{Datasets} & \textbf{Settings and Specs.} \\
			\midrule
			\multirow{3}{*}{Pointmaze} & (large-dense & P-env-\textcircled{1}: (0,1,1); 2M steps \\
			& umaze-dense & P-env-\textcircled{2}: (1,0,1); 2M steps \\
			& medium-dense) & P-ins-\textcircled{3}: (0.9,1,1); 2M steps \\
			\midrule
			\multirow{2}{*}{Quad-X} & (spheres, wide & Q-env-\textcircled{1}: (1,1,0,1,1); 1M steps \\
			& narrow, crossing, low) & Q-env-\textcircled{2}: (1,1,1,0,1); 1M steps \\
			\midrule
			\multirow{2}{*}{Half-Cheetah} & \multirow{2}{*}{(expert, medium)}
			&  HC-ins-\textcircled{1}: (1.0, 0.9); 2M steps \\
			& & HC-ins-\textcircled{2}: (0.9, 0.9); 2M steps \\
			\midrule
			\multirow{1}{*}{Hopper}    & \multirow{1}{*}{(expert, medium)} &  HO-ins: (0.9, 1.0); 1M steps \\
			\midrule
			\multirow{1}{*}{Walker2D} & \multirow{1}{*}{(expert)}
			&   W-ins: (0.75); 2M steps \\
			\bottomrule
		\end{tabular}
	}
\end{table}

In this paper, we consider six classical offline RL algorithms as the original algorithms used for training original models, including BCQ \cite{Fujimoto2019}, BEAR \cite{Kumar2019}, CQL \cite{Kumar2020}, IQL \cite{kostrikov2022offline}, PLAS-P \cite{Zhou2021} and TD3+BC \cite{Fujimoto2021}. We use [BCQ, BEAR, CQL, IQL,PLAS-P, TD3+BC] for Pointmaze, [BCQ, BEAR, IQL, PLAS-P, TD3+BC] for Half-Cheetah and Walker2D, [BCQ, IQL, TD3+BC] for Quad-X and Hopper. We adopt implementations of algorithms primarily from the d3rlpy library \cite{Seno2022}. We consider the following unlearning baselines.

\noindent(1) \textbf{Finetune}: this baseline continues the training process of a model with only trajectories in $D_r$, aims to mitigate the influence of $D_f$ with catastrophic forgetting.

\noindent(2) \textbf{Random reward (Rnd. Rew.)}: this approach assigns random rewards to trajectories in $D_f$, and keeps training from both $D_r$ and the modified $D_f$. Following \cite{Gong2025}, we generate random rewards by sampling from a uniform distribution whose maximum and minimum are set to the highest and lowest rewards observed in the entire offline dataset. This approach shows same motivations with existed MU methods \cite{Golatkar2020,fan2024salun}, except that the assigned targets are switch from labels of samples to rewards for state-action pairs.

\noindent(3) \textbf{Negative reward (Neg. Rew.)}: this approach is inspired by return-minimization approaches \cite{Ye2025, Gong2025}, aims to achieve forgetting by minimizing the return an agent will accumulate when seeing trajectories from $D_f$. This method takes trajectories from $D_f$ and flips corresponding rewards as their negatives, then fine-tunes the model on both $D_r$ and modified $D_f$. Such an idea can connect with gradient ascent approaches in MU \cite{Thudi2022}.

\noindent(4) \textbf{TrajDeleter}\cite{Gong2025}: an unlearning method tailored from offline RL, with an forgetting phases with reward flipping, follows a convergence training phase which urges the model to produce judgments about trajectories from $D_r$ that similar to the original model $M_{\text{ori}}$.

We evaluate unlearning methods from two primary aspects: unlearning efficacy and utility preservation. For unlearning efficacy, we examine both alignment with the retrained reference and policy  auditing. We consider the following four metrics.

\noindent(1) \textbf{Critic $Q$ value distance}:  we measure the mean absolute difference between the critic evaluations of the unlearned model and the retrained reference on $D_f$. A smaller distance indicates closer alignment with the retrained critic.

\noindent(2) \textbf{Policy distance}: we use the original model's critic to evaluate the actions generated by the unlearned and retrained policies on states from $D_f$. We then compute the Wasserstein distance between the two resulting value distributions. A smaller distance indicates closer behavioral alignment between the unlearned policy and the retrained reference.

\noindent(3) \textbf{Policy auditing}: we adapt ORL-AUDITOR \cite{Du2024}  to examine whether the unlearned policy retains statistical evidence of having learned from $D_f$. An external critic, trained on $D_f$ through temporal-difference updates, is used to evaluate the expected returns induced by the audited policies. We additionally train five shadow models on $D_f$ using the same offline RL algorithm $\mathcal{L}$ as $M_{\text{ori}}$ to construct reference distributions for statistical testing. We audit both $M_{\text{cur}}$ and $M_{\text{ref}}$ and report the gap between their auditing success rates. A smaller gap indicates closer privacy behavior to the retrained reference.

\noindent(4) \textbf{Gap in cumulative rewards}: unlike the preceding model- and audit-level metrics, this metric directly evaluates rollout utility. For each seed, we perform 50 rollout episodes for each agent and compute its average cumulative reward. We report the absolute gap between the average returns of the unlearned and retrained agents. A smaller gap indicates better utility alignment with the retrained reference.

Since the scales of the distance and rollout-gap metrics vary substantially across offline RL algorithms and environments, we normalize each result by the performance of Finetune under the same setting and base algorithm. We then use the geometric mean to aggregate the normalized results across algorithms:
$$\mathrm{score} = \left(\prod^{n}_{i=1}\mathrm{score}_i\right)^{\frac{1}{n}},$$
where $\mathrm{score}_i$ denotes the result obtained with the $i$-th offline RL algorithm, averaged over five seeds and normalized by the corresponding Finetune result. A lower aggregated score indicates better performance.

\subsection{Results and Discussions}
\label{sec:Empirical Evaluations}

\begin{table}[htbp]
	\centering
	\caption{Performance of unlearning methods under distance metrics, normalized by the performance of Finetune under same conditions.  In metrics: `C': critic distance, `P' policy distance. Best results are in bold, second-best results are underlined. }
	\label{tab: policy distance and critic distance}
	\setlength{\tabcolsep}{1.0mm}
	\begin{tabular}{lccccc}
		\toprule

		Setting-Metric & Rnd.Rew. & Neg.Rew. & TrajDeleter & Finetune & SARAVI \\
		\midrule
		P-env-\textcircled{1}-C & 1.43 & 1.09 & 1.03 &\underline{1.00} & \textbf{1.00} \\
		P-env-\textcircled{2}-C & 1.48 & \textbf{0.78} & \underline{0.86} & 1.00 & 0.95 \\
		P-ins-\textcircled{3}-C & 1.17 & 1.95 & 1.45 &\textbf{1.00} & \underline{1.11} \\
		P-env-\textcircled{1}-P & 1.18 & 1.21 & 1.15 & \underline{1.00} & \textbf{0.92} \\
		P-env-\textcircled{2}-P & \underline{0.95} & 0.98 & 1.00 & 1.00 & \textbf{0.95} \\
		P-ins-\textcircled{3}-P & 1.05 & 1.48 & 1.48 &\underline{1.00} & \textbf{0.97} \\
		\midrule
		Q-env-\textcircled{1}-C & 1.03 & 1.00 & 1.02 & \underline{1.00} & \textbf{0.94} \\
		Q-env-\textcircled{2}-C & 3.93 & 1.32 & 1.13 & \underline{1.00} & \textbf{0.99} \\
		Q-env-\textcircled{1}-P & 1.07 & 1.05 & 1.02 & \underline{1.00} & \textbf{0.95} \\
		Q-env-\textcircled{2}-P & 1.01 & 1.17 & 1.05 & \underline{1.00} & \textbf{0.86} \\
		\midrule
		HC-ins-\textcircled{1}-C & 1.18 & 13.03 & 4.55 & \underline{1.00} & \textbf{0.99} \\
		HC-ins-\textcircled{2}-C & 1.69 & 19.38 & 7.00 & \underline{1.00} & \textbf{0.95} \\
		HC-ins-\textcircled{1}-P & 1.03 & 1.16 & \textbf{0.93} & 1.00 & \underline{0.98} \\
		HC-ins-\textcircled{2}-P & \underline{1.01} & 1.12 & 1.19 & \textbf{1.00} & 1.10 \\
		\midrule
		HO-ins-C & 2.16 & 51.54 & 27.16 & \underline{1.00} & \textbf{0.97} \\
		HO-ins-P & 0.97 & \textbf{0.79} & 0.97 & 1.00 & \underline{0.81} \\
		\midrule
		W-ins-C & 3.25 & 25.97 & 15.41 & \textbf{1.00} & \underline{1.01} \\
		W-ins-P & 1.01 & 1.05 & 1.01 & \underline{1.00} & \textbf{1.00} \\
		\bottomrule
	\end{tabular}

\end{table}

\begin{figure*}[htbp!]
	\centering
	\includegraphics[width = 1.0\textwidth]{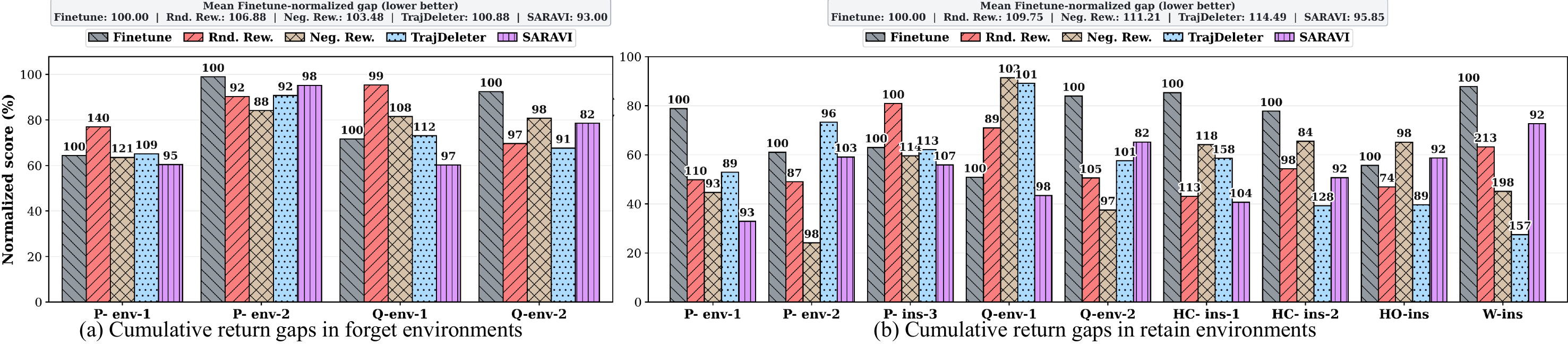}%
	\centering
	\caption{The rollout returns obtained by models unlearned with different methods, and the gaps computed with $M_\text{ref}$ under same conditions. The returns are scaled using $\min$-$\max$ normalization, and we report the gaps of each method on top of their bars, in which gaps are normalized by Finetune. }
	\label{fig: reward gap}
\end{figure*}

\noindent \textbf{Overview.} We report the normalized results of unlearning methods under distance metrics in Table \ref{tab: policy distance and critic distance}. The ORL-AUDITOR auditing success rate and gaps are presented in Table \ref{tab: orlauditor gap}. Figure \ref{fig: reward gap} reports the cumulative returns obtained by unlearned models, and the corresponding gaps. Due to space constraints, the detailed results in distance metrics are presented in Appendix \ref{sec:appendix detail results}, with confidence intervals provided.

An observation from tables and figure is that our SARAVI method achieves promising results across behavior alignment, policy auditing and rollout utility. The advantage of SARAVI is more prominent in environment-level unlearning tasks: SARAVI is placed as the best approach in 7 out of 8 environment-level tasks in minimizing distance with $M_\text{ref}$ (Table \ref{tab: policy distance and critic distance}), and achieves the lowest auditing gap in P-env-\textcircled{2}, Q-env-\textcircled{1} and Q-env-\textcircled{2}. SARAVI also maintains the lowest rollout gaps in the forget environments in multiple tasks. These results indicate that SARAVI provides strong alignment with the retrained reference while maintaining favorable auditing and rollout utility performance. No single baseline achieves a comparable combination across these evaluation dimensions.

\noindent \textbf{Reward Manipulation Approaches: direct perturbation often leads to misalignment.} Random reward and Negative reward exhibit substantial variations across the evaluated metrics. Although these approaches achieve the smallest auditing gaps in several instance-level settings (Table \ref{tab: orlauditor gap}), their critic evaluations can remain far from those of $M_\text{ref}$ under the same regimes. For example, in W-ins-C of Table \ref{tab: policy distance and critic distance}, Rnd. Rew. and Neg. Rew. obtain normalized critic distances of 3.25 and 25.97, respectively, both substantially larger than Finetune. Directly replacing the rewards associated with $D_f$ provides no explicit control over how far the resulting value targets deviate from those induced by retraining on $D_r$. Consequently, the resulting critic shifts can propagate to the learned policy and rollout behavior, producing uneven alignment with $M_\text{ref}$ across different evaluation dimensions.

\begin{table}[htbp]
	\centering

	\caption{The average ORLAuditor success rate (\%) of models obtained by unlearning methods, and the gap computed with the retrained model. ``G: ($\cdot$)'' denotes the gap. Best results are in bold, second-best results are underlined.}
	\label{tab: orlauditor gap}
	\setlength{\tabcolsep}{1.0mm}
	\scalebox{0.90}{
		\begin{tabular}{ccccccc}
			\toprule
			Setting & Retrain & Finetune & Rnd. Rew. & Neg. Rew. & TrajDeleter & SARAVI(Ours) \\
			\midrule
			P-env-\textcircled{1} & 4.68 & \makecell{10.71\\\scriptsize G: (6.20)} & \makecell{10.14\\\scriptsize G: (\textbf{5.71})} & \makecell{10.59\\\scriptsize G: (6.14)} & \makecell{10.67\\\scriptsize G: (6.28)} & \makecell{10.30\\\scriptsize G: (\underline{5.85})} \\

			P-env-\textcircled{2} & 5.87 & \makecell{20.40\\\scriptsize G: (\underline{14.53})} & \makecell{23.31\\\scriptsize G: (17.48)} & \makecell{23.92\\\scriptsize G: (18.13)} & \makecell{21.84\\\scriptsize G: (16.01)} & \makecell{19.63\\\scriptsize G: (\textbf{13.77})} \\
			P-ins-\textcircled{3} & 10.31 & \makecell{10.59\\\scriptsize G: (\underline{1.39})} & \makecell{10.69\\\scriptsize G: (1.40)} & \makecell{10.35\\\scriptsize G: (1.71)} & \makecell{9.89\\\scriptsize G: (1.50)} & \makecell{10.40\\\scriptsize G: (\textbf{1.38})} \\
			\midrule
			Q-env-\textcircled{1} & 15.95 & \makecell{26.03\\\scriptsize G: (10.13)} & \makecell{26.61\\\scriptsize G: (10.65)} & \makecell{26.73\\\scriptsize G: (10.83)} & \makecell{26.03\\\scriptsize G: (\underline{10.07})} & \makecell{25.84\\\scriptsize G: (\textbf{9.96})} \\
			Q-env-\textcircled{2} & 22.68 & \makecell{26.62\\\scriptsize G: (5.11)} & \makecell{24.93\\\scriptsize G: (5.64)} & \makecell{26.02\\\scriptsize G: (\underline{4.81})} & \makecell{25.35\\\scriptsize G: (5.14)} & \makecell{26.19\\\scriptsize G: (\textbf{4.60})} \\
			\midrule
			HC-ins-\textcircled{1} & 18.92 & \makecell{20.68\\\scriptsize G: (3.16)} & \makecell{18.94\\\scriptsize G: (\textbf{1.14})} & \makecell{18.68\\\scriptsize G: (1.68)} & \makecell{17.70\\\scriptsize G: (2.50)} & \makecell{19.40\\\scriptsize G: (\underline{1.56})} \\
			HC-ins-\textcircled{2} & 28.08 & \makecell{29.28\\\scriptsize G: (5.68)} & \makecell{27.68\\\scriptsize G: (\underline{4.40})} & \makecell{28.44\\\scriptsize G: (5.16)} & \makecell{29.84\\\scriptsize G: (5.84)} & \makecell{27.56\\\scriptsize G: (\textbf{3.48})}  \\
			\midrule
			HO-ins & 33.33 & \makecell{29.36\\\scriptsize G: (8.38)} & \makecell{31.38\\\scriptsize G: (\textbf{6.12})} & \makecell{23.98\\\scriptsize G: (9.97)} & \makecell{33.21\\\scriptsize G: (6.61)} & \makecell{30.76\\\scriptsize G: (\underline{6.48})}  \\
			\midrule
			W-ins & 1.75 & \makecell{1.87\\\scriptsize G: (\underline{1.34})} & \makecell{0.58\\\scriptsize G: (2.10)} & \makecell{1.02\\\scriptsize G: (\textbf{1.30})} & \makecell{0.35\\\scriptsize G: (2.03)} & \makecell{1.17\\\scriptsize G: (1.57)} \\
			\bottomrule
		\end{tabular}
	}

\end{table}

\noindent \textbf{TrajDeleter: follow-up convergence only partially corrects reward-induced shifts.} TrajDeleter mitigates the distortion introduced by reward manipulation through an additional convergence phase. Compared with Random reward and Negative reward, it generally provides closer approximations to $M_\text{ref}$ in critic and policy alignment, particularly in environment-level settings.  However, noticeable discrepancies remain in several instance-level tasks. For example, in HC-ins-\textcircled{1}-C of Table \ref{tab: policy distance and critic distance}, TrajDeleter reduces the normalized critic distance from 13.03 under Neg. Rew. to 4.55, but remains farther from the retrained reference than Rnd. Rew. (1.18) and Finetune (1.00). These results suggest that the convergence phase can recover from the initial reward-induced perturbation, but does not always remove its effect. More generally, manipulating transition components such as rewards \cite{Gong2025} or next states \cite{Ye2025} introduces surrogate training signals that need not coincide with those produced by retraining on $D_r$, making it difficult to simultaneously control forgetting and retain-set alignment.

\noindent \textbf{Finetune: utility preservation with gaps in auditing and alignment.} Surprisingly, the Finetune method serves as a strong baseline, demonstrating highly competitive performance in matching the agent's rollout returns and approximating evaluations and action predictions. Specifically, as shown in Table \ref{tab: policy distance and critic distance} Finetune achieves the best or second-best alignment in 6 of the 8 setting–metric combinations in the MuJoCo tasks, and is often placed as the second-best approach in Pointmaze and Quad-X tasks. This result is reasonable: continued optimization exclusively on $D_r$ preserves the original learning objective while removing $D_f$ from subsequent updates. However, Finetune alone does not explicitly encourage the model to depart from evaluations associated with the forgotten trajectories. In the environment-level Pointmaze and Quad-X settings, Finetune therefore retains larger policy distances and auditing gaps than SARAVI in several cases, together with larger rollout gaps in the corresponding forget environments. These observations suggest that Finetune provides a stable basis for preserving valid behavior, while additional adjustments can further improve approximation to the retrained reference.

\begin{table}[htbp]
	\centering
	\caption{Statistical comparison between SARAVI and TrajDeleter using one-sided Wilcoxon signed-rank tests on evaluation results, paired by seeds, algorithms and settings.}
	\label{tab:statistical test}
	\setlength{\tabcolsep}{1mm}
	\begin{tabular}{lccc}
		\toprule
		Task-Metric
		& \makecell{Mean\\ Improvement}
		& \makecell{Median\\ Improvement}
		& $p$-value
		\\
		\midrule
		Pointmaze-Policy
		& 13.02 & 0.331 & $<$0.0001   \\
		Pointmaze-Critic
		& 1.62 & 0.20 & 0.0337  \\
		\midrule
		Quad-X-Policy
		& 60.70 & 1.26 & 0.0017  \\
		Quad-X-Critic
		& 4.83 & 1.98 & 0.0002  \\
		\midrule
		HalfCheetah-Policy
		& -1.64 & -4.81 & 0.6377  \\
		HalfCheetah-Critic
		& 119.09 & 135.03 & $<$0.0001  \\
		\midrule
		Hopper-Policy
		& 0.72 & 0.66 & 0.0277  \\
		Hopper-Critic
		& 37.00 & 42.22 & $<$0.0001  \\
		\midrule
		Walker2D-Policy
		& 0.07 & 0.01 & 0.4348  \\
		Walker2D-Critic
		& 34.54 & 38.42 & $<$0.0001  \\
		\bottomrule
	\end{tabular}

\end{table}

\noindent \textbf{SARAVI: regulated variance inflation facilitates balanced approximation.}  SARAVI builds upon the strong alignment provided by Finetune and further adjusts the critic through controlled relative-advantage inflation. This additional operation yields clear improvements over Finetune in the environment-level tasks. Across the four environment-level settings, SARAVI consistently reduces policy distance and achieves closer or comparable critic alignment relative to Finetune (these improvements over Finetune are also statistically significant when aggregated within each benchmark, as shown in Table \ref{tab:statistical test with Finetune} in Appendix \ref{sec:appendix detail results}). Similar gains are also observed in policy auditing and rollout evaluation, where SARAVI generally produces smaller gaps from the retrained reference. These results indicate that Finetune provides an effective basis for preserving valid behavior, while shaping the relative-advantage distribution can further reduce the remaining discrepancy from $M_\text{ref}$. The constrained variance inflation and shape-aware regularization act as a complement to Finetune, helps facilitating  approximations of $M_\text{ref}$.

To examine whether these improvements persist across runs, we further conduct one-sided Wilcoxon signed-rank tests on paired evaluation results between SARAVI and TrajDeleter, with results summarized in Table \ref{tab:statistical test}. The improvements are statistically significant for both policy and critic alignment in Pointmaze and Quad-X. Significant critic improvements are also observed across the three MuJoCo benchmarks. The policy results in MuJoCo are less uniform: the improvement remains significant on Hopper, whereas no statistically significant advantage is observed on Half-Cheetah or Walker2D. These results reinforce SARAVI's advantage in the environment-level settings, while also revealing a clear discrepancy between the Pointmaze/Quad-X tasks and the MuJoCo tasks. We therefore discuss it in the following section.

\subsection{Discussion of High- and Low-Divergence Regimes}
The advantage of SARAVI is most evident in the environment-level Pointmaze and Quad-X tasks, where it provides strong alignment together with favorable auditing and rollout results. In contrast, the MuJoCo instance-level experiments exhibit more mixed behavior. Finetune is highly competitive in critic and policy alignment. Compared with Finetune, SARAVI achieves closer alignment with the retrained reference in 6 of the 8 setting–metric comparisons in Table II, while reducing auditing and rollout gaps in 2 of the 4 MuJoCo settings. Other baselines also perform favorably in a few settings, and no single method dominates across the MuJoCo tasks. These results indicate a clear difference between the environment-level and instance-level regimes.

To study this difference, we examine the MMD between samples from $D_f$ and $\tilde{D}_r$ in the MuJoCo tasks, where $\tilde{D}_r$ is constructed by randomly sampling from $D_r$ the same number of trajectories as in $D_f$. The resulting MMD values generally fall within [0.01, 0.10]. In comparison, the corresponding values in Pointmaze and Quad-X fall within [0.12, 0.44]. This distinction follows from their dataset construction. In MuJoCo, $D_f$ and $D_r$	are collected from the same environments under identical or similar behavior policies, giving them highly overlapping state-action support. In Pointmaze and Quad-X, they are mainly collected from different environments with different layouts and transition dynamics, leading to greater separation between the two sets.

This difference is also reflected in the effect of deletion on the retrained model. When $D_f$ occupies a more distinct region of the training support (i.e., the high-divergence regime), removing it produces a larger change in the data distribution seen during retraining and a more visible shift from $M_\text{ori}$ to $M_\text{ref}$. In contrast, in the low-divergence regime, where $D_f$ and $D_r$ are highly similar, retraining removes largely redundant samples and induces a smaller model shift. This interpretation is consistent with the information-theoretic perspective of \cite{foster2025an, Spartalis2025}, which suggests that removing redundant samples should induce only minor changes to the learned model. In this view, benefits from additional operations incurred by reward-manipulations or variance inflation may be limited.  As such, we state that our SARAVI is primarily beneficial in cases where the $D_f$ is of high divergence with the $D_r$, and is preferred for environment-level unlearning requests such as Pointmaze and Quad-X tasks, similar to settings considered in prior reinforcement unlearning work \cite{Ye2025}.

\begin{figure*}[htbp!]
	\centering
	\includegraphics[width=1.0\textwidth]{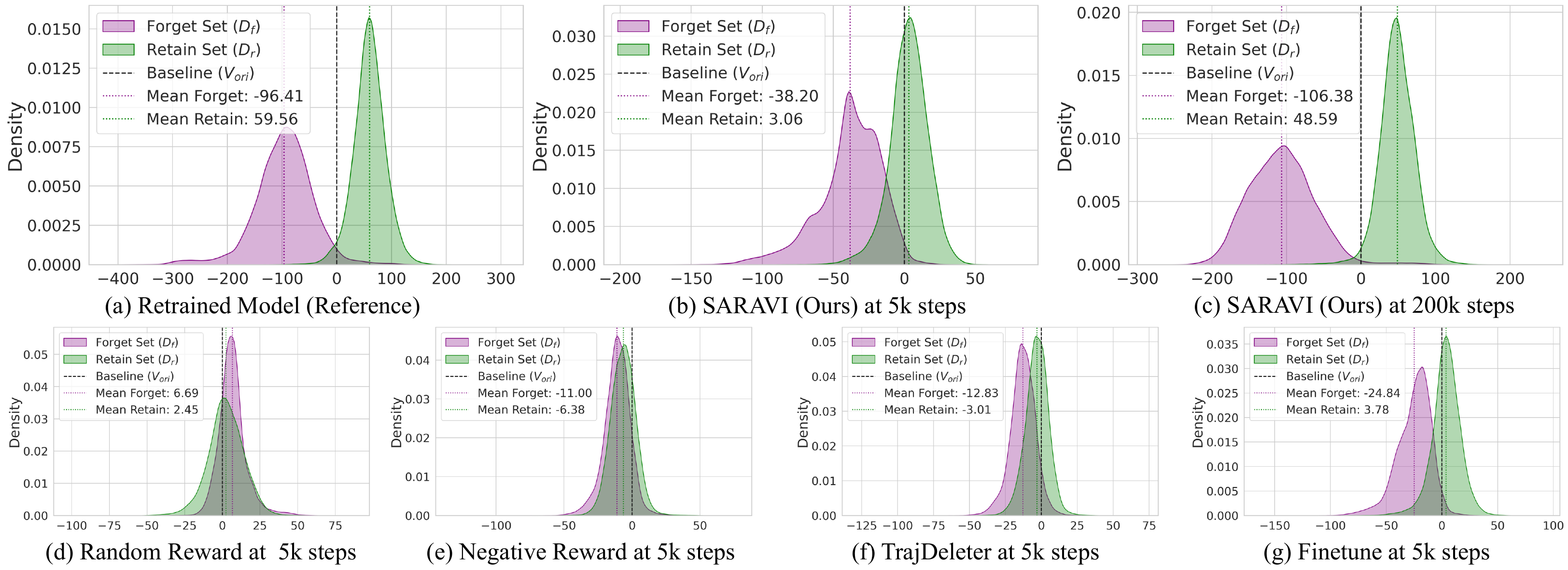}%
	\centering
	\caption{Visualizations of relative advantage distributions of models that are unlearned with different methods, using the CQL algorithm in the task P-env-\textcircled{2}.}
	\label{fig: vis advantage exp.}
\end{figure*}

\begin{figure*}[htbp!]
	\centering
	\includegraphics[width=1.0\textwidth]{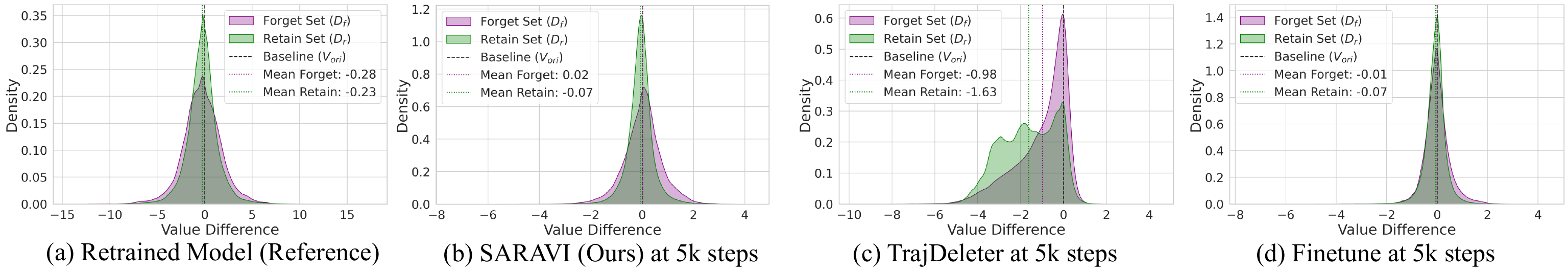}%
	\centering
	\caption{Visualizations of relative advantage distributions of models that are unlearned with different methods, using the BCQ algorithm in the task P-ins-\textcircled{3}.}
	\label{fig: vis advantage exp ins.}
\end{figure*}

\subsection{Induced Relative Advantage Distributions of Unlearning Methods.}
To examine how different unlearning operations alter critics' value evaluations, we visualize their induced relative advantage distributions in Figs. \ref{fig: vis advantage exp.} and \ref{fig: vis advantage exp ins.}. Fig. \ref{fig: vis advantage exp.} considers deploying CQL in P-env-\textcircled{2} setting, where removing the target dataset induces a pronounced change in the retrained reference: its relative advantages on $D_f$ exhibit both a mean shift and a broader distribution than those on $D_r$. SARAVI moves the critic toward this characteristic profile within the 5k-step unlearning budget, and continued optimization further approaches the reference distribution. In comparison, Random reward, Negative reward, and TrajDeleter produce relatively concentrated distributions around similar value ranges for $D_f$ and $D_r$, missing the broad evaluation shift exhibited by $M_\text{ref}$. Finetune induces a more visible separation between the two sets, but the resulting shift remains smaller than that of the retrained reference.

Fig. \ref{fig: vis advantage exp ins.} provides a complementary case under the P-ins-\textcircled{3} setting. Here, the retrained model itself exhibits concentrated and highly overlapping relative advantage distributions on $D_f$ and $D_r$, indicating that removing the sampled trajectories causes only limited changes in critic evaluations. Correspondingly, SARAVI maintains a concentrated evaluation close to the retrained reference. Finetune shows a similarly mild change. This contrast between the two settings illustrates the necessity of incorporating regularization to variance inflation.

\subsection{Unlearning Efficiency}

We further evaluate how efficiently each method reaches a fixed policy-alignment target. For each evaluated configuration, we use the policy distance achieved by TrajDeleter after 10k optimization steps as the target. Retrain, Finetune, Rnd. Rew., Neg. Rew., and SARAVI are allowed to run for at most 100k steps and are evaluated every 1k steps. A run is considered successful when its policy distance remains below the target for two consecutive evaluations; otherwise, it is marked as unsuccessful after exhausting the 100k-step budget. We conduct this evaluation with IQL, PLAS-P, and TD3+BC under the two environment-level Pointmaze settings using five seeds, on a workstation equipped with an NVIDIA RTX2080Ti GPU, with results summarized in Table \ref{tab:cost-efficiency}.

\begin{table}[htbp]
	\centering
	\caption{The success rate of methods in matching TrajDeleter's performance in 10k optimization steps, and the median values of steps and time they used. We also report the median critic distance on $D_f$, measured with the fully retrained model.}
	\label{tab:cost-efficiency}
	\setlength{\tabcolsep}{1mm}
	\begin{tabular}{ccccc}
		\toprule
		Method
		& Success Rate
		& Step
		& Time (Min)
		& Critic Distance
		\\
		\midrule

		Retrain
		& 0.57 & 61k & 15.72 & 9.51  \\
		\midrule

		Finetune
		& 1 & 4k & 0.83 & 5.11 \\
		\midrule

		Rnd.Rew.
		& 0.63 & 9.5k & 1.93 &12.43 \\
		\midrule

		Neg.Rew.
		& 0.70 & 11.5k & 2.03 & 6.13 \\
		\midrule

		SARAVI(Ours)
		& 1 & 3k & 1.38 & 4.98 \\
		\bottomrule
	\end{tabular}

\end{table}

SARAVI and Finetune are the only methods that reach the target in all evaluated runs. SARAVI requires the fewest median optimization steps, whereas Finetune achieves the lowest median GPU time. The difference between these two efficiency measures is expected, as the per-step computational cost depends on both the underlying offline RL algorithm and the additional operations introduced for the forget set. SARAVI therefore achieves higher optimization-step efficiency at a moderately higher per-step computational cost. Notably, the models produced by SARAVI also exhibit the lowest critic distance, suggesting that its faster policy alignment does not compromise critic alignment. In contrast, the remaining approaches reach the target in only 57\% to 70\% of runs and require larger optimization budgets.

\subsection{Ablation Studies}

We ablate the major components of SARAVI in the Pointmaze environment and report the results in Table \ref{tab: ablation study}. Removing any component increases the overall normalized score, with the largest degradation occurring when both $L_{\text{sar}}$ and $L_{\text{var\text{-}2}}$ are removed (1.16). The effect is particularly evident in critic and rollout alignment: without these two constraints, the critic distance and cumulative reward gap reach 2.00 and 1.45, respectively, in P-env-\textcircled{1}. Removing $L_{\text{var\text{-}2}}$ alone also yields a marked increase in critic distance (1.80), indicating that the relative-deviation constraint primarily controls the magnitude of variance expansion, while $L_{\text{sar}}$ provides complementary distribution-shape regularization. Removing $L_{\text{var\text{-}1}}$ produces a smaller overall degradation (1.03), with its effect mainly reflected in rollout alignment.

\begin{table}[htbp]
	\centering
	\caption{Changes in performance of several metrics, when detaching essential components of SARAVI, in Pointmaze experiments. Results are normalized by SARAVI's performance under same conditions.}
	\label{tab: ablation study}
	\setlength{\tabcolsep}{2mm}
	\begin{tabular}{lccccc}
		\toprule
		Setting/Variant  & \makecell{w/o\\ $R_\text{std}$}  & \makecell{w/o\\ $L_{\text{var-2}}$} & \makecell{w/o \\ $L_{\text{sar}}$} & \makecell{w/o \\ $L_{\text{var-1}}$} & \makecell{w/o \\ $L_{\text{sar}}+L_{\text{var-2}}$} \\
		\midrule
		P-env-\textcircled{1}-A &  \textbf{0.97} & \underline{0.97} & 1.09 & 1.02 & 1.00 \\
		P-env-\textcircled{2}-A & 1.04 & 1.11 & 1.08 & \underline{1.00} & 1.08 \\
		\midrule
		P-env-\textcircled{1}-P & 1.00 & \underline{0.95} & 1.00 & 0.98 & \textbf{0.92} \\
		P-env-\textcircled{2}-P & 1.00 & \underline{0.98} & 1.00 & 0.99 & \textbf{0.97} \\
		\midrule
		P-env-\textcircled{1}-C  & 1.02 & 1.80 & 1.00 & \textbf{1.00} & 2.00 \\
		P-env-\textcircled{2}-C & 1.02 & 1.09 & \textbf{0.97} & 1.01 & 1.09 \\
		\midrule
		P-env-\textcircled{1}-R & 1.37 &1.27 &1.18 & \underline{1.18} & 1.45\\
		P-env-\textcircled{2}-R & 1.11 &\textbf{0.95} &\underline{0.95} & 1.08 & 1.07\\
		\midrule
		Overall   & 1.06 & 1.11 & 1.03 & \underline{1.03} & 1.16 \\
		\bottomrule
	\end{tabular}

\end{table}

The adaptive scaling mechanism further improves the balance among these objectives. Without $R_{\text{std}}$, the overall score increases to 1.06, with cumulative reward gaps rising to 1.37 and 1.11 in the two settings. This effect is considerably larger than its influence on policy and critic distances, showing that adaptive attenuation is particularly useful for limiting behavioral drift as unlearning proceeds. Overall, the ablations indicate that SARAVI benefits from the joint operation of variance expansion, distributional constraints, and adaptive control, rather than from unconstrained perturbation alone.

\begin{figure}[htbp!]
	\centering
	\includegraphics[width=0.48\textwidth]{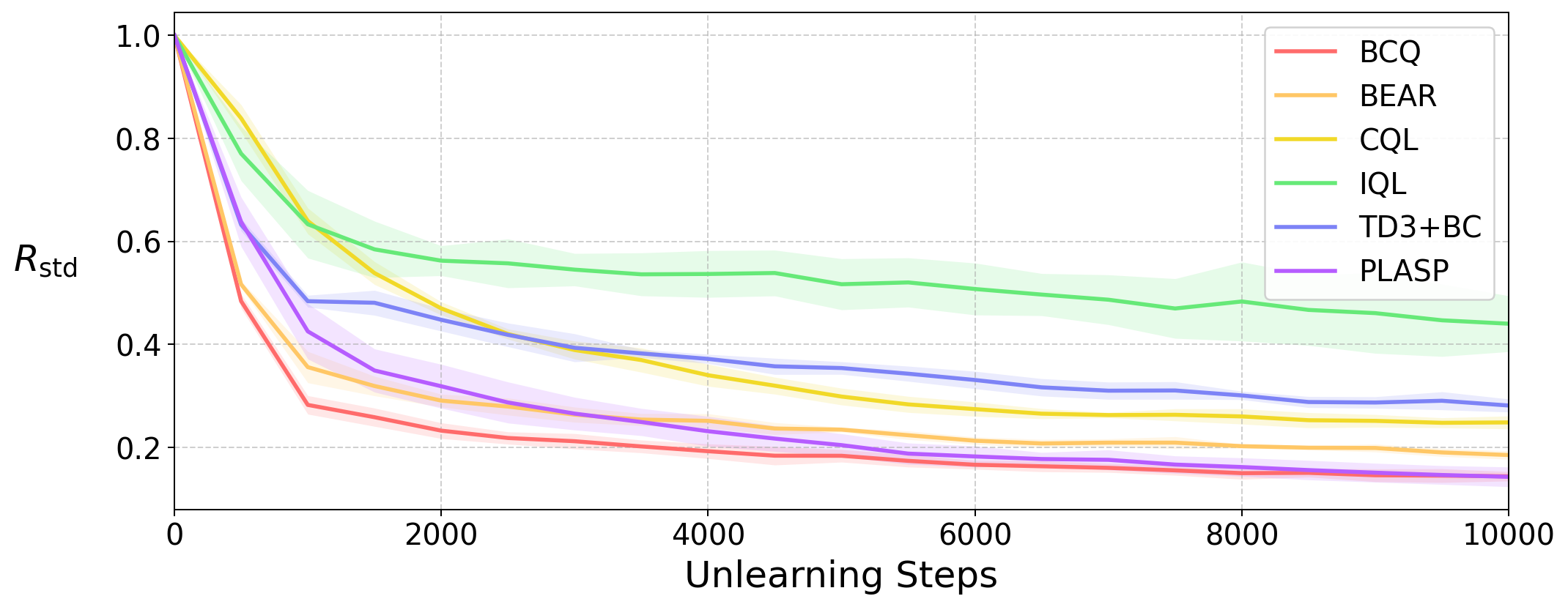}%
	\centering
	\caption{Evolution of the adaptive ratio $R_\text{std}$ during the unlearning process across six offline RL algorithms, in P-env-\textcircled{2} experiments. Results are averaged over five seeds.}
	\label{fig: std ratio unlearning curves}
\end{figure}

To further investigate the role of this dynamic scaling, Fig. \ref{fig: std ratio unlearning curves} visualizes the decay trajectory of $R_\text{std}$ across different base algorithms. The curves exhibit a consistent two-stage pattern: an initial decline followed by a stabilized tail. This decay reflects the optimization progression of SARAVI. In the initial phase, the variance inflation term $L_\text{var-1}$ increases the standard deviation of relative advantage distribution over the forget set. Consequently, the denominator of $R_\text{std}$ expands, driving the ratio down. As unlearning proceeds, the variance expansion is restricted by the shape-aware regularization and deviation constraints, causing $R_\text{std}$ to stabilize, and $R_{\text{std}}$ eventually stabilizes at a lower level. Accordingly, $\lambda_1$ and $\lambda_2$ settle at reduced values, shifting the relative emphasis of optimization toward finetuning. This trajectory is consistent with the intended role of $R_{\text{std}}$: applying stronger distributional perturbation early in unlearning and attenuating its influence as the model moves away from $M_{\text{ori}}$.

\begin{table}[htbp]
	\centering
	\caption{Hyper-parameter study results, normalized by SARAVI's performance under same conditions. In metrics, `A': auditing gap, `P': policy distance, `C': critic distance, `R' cumulative reward gap. In variant names: `Q': quantile numbers, `W': assigned weights to $R_\text{std}$ when setting $\lambda_1, \lambda_2$, `Cl-0.1': change the clipping range of $R_\text{std}$ from [0.01, 0.99] to [0.1, 0.9] and ``no clip'' corresponds to no clipping.}
	\setlength{\tabcolsep}{1.5mm}
	\begin{tabular}{lccccccc}
		\toprule
		Setting/Variant  & Q-8 & Q-10 & Q-32 & W-1 & W-0.3 & Cl-0.1 & no clip \\
		\midrule
		Q-env-\textcircled{1}-A & \textbf{0.95} & 1.03 & 0.96 & 1.08 & 1.07 & \underline{0.95} & 1.04 \\
		Q-env-\textcircled{2}-A & \textbf{0.72} & 0.99 & 1.38 & 1.15 & 1.38 & 1.27 & \underline{0.85} \\
		\midrule
		Q-env-\textcircled{1}-P & 1.00 & 1.00 & \textbf{0.98} & 1.01 & \underline{0.99} & 0.99 & 1.00 \\
		Q-env-\textcircled{2}-P & 1.07 & \underline{1.05} & 1.33 & 1.37 & 1.28 & 1.18 & 1.18 \\
		\midrule
		Q-env-\textcircled{1}-C & 1.00 & 1.00 & \underline{1.00} & 1.01 & 1.00 & 1.00 & \textbf{0.99} \\
		Q-env-\textcircled{2}-C& \underline{1.00} & 1.00 & 1.00 & 1.00 & 1.01 & 1.00 & 1.00 \\
		\midrule
		Q-env-\textcircled{1}-R & 1.02 & 1.10 & 1.08 & 1.09 & 1.12 & 1.08 & \underline{1.01} \\
		Q-env-\textcircled{2}-R & 1.12 & 1.08 & \underline{0.94} & \textbf{0.93} & 1.13 & 1.11 & 1.07 \\
		\midrule
		Overall  & \textbf{0.98} & 1.03 & 1.07 & 1.08 & 1.11 & 1.07 & 1.01 \\
		\bottomrule
	\end{tabular}
	\label{tab: hyper-parameter study}
\end{table}

We also examine the sensitivity of SARAVI to the number of quantiles, the weighting of $R_{\text{std}}$, and its clipping range in Table \ref{tab: hyper-parameter study}. Across all tested configurations, the overall normalized score ranges from 0.98 to 1.11, and no alternative configuration dominates the default across metrics and settings. In particular, critic alignment is highly stable, with normalized critic distances remaining within 0.99--1.01 for all variants. Varying the number of quantiles produces moderate changes in aggregate performance, although larger variations appear in the auditing and policy metrics of Q-env-\textcircled{2}.

The adaptive weight has a more visible effect on the overall trade-off, with the largest changes again appearing in the Q-env-\textcircled{2} policy distance. In comparison, modifying the clipping range has a limited aggregate effect. These results show that SARAVI remains stable under reasonable changes to quantile choice and clipping, while the relative weighting of its perturbation and regularization objectives has a stronger influence on the resulting alignment.

\section{Conclusion}

In this paper, we study the problem of offline reinforcement unlearning. We propose the relative advantage function to investigate the effect of trajectory absence on the retrained model. By setting the original model's state evaluation as baseline, our study shows that removing target trajectories  induces variance inflation in the model's relative advantage evaluation distribution over forget trajectories. Motivated by this observation, we propose SARAVI, an approximate unlearning method that combines constrained variance inflation with shape-aware regularization to approximate the retrained baseline while preserving utility on retained data. Extensive experiments on offline RL tasks demonstrate that SARAVI shows clear advantage in policy auditing, alignment and utility metrics, especially in environment-level unlearning tasks.

Our future work will explore reinforcement unlearning in settings where the forget set is inaccessible, thereby relaxing the deployment requirements of current methods. Another important direction is to evaluate and improve robustness against adaptive, unlearning-aware privacy attacks \cite{Naderloui2025} and poisoning attacks \cite{Di2023}. Finally, we are interested in developing strategies for low-divergence deletion requests. Information-theoretic formulations may provide a promising basis for characterizing and handling such regimes.

		\section*{Acknowledgment}

		We would like to thank the anonymous reviewers for their constructive comments. The work of H. Zhang and F. Ye is supported by the National Natural Science Foundation of China (Grant No. 62401258) and the Natural Science Foundation of Jiangsu Province (Grant No. BK20241380). The work of Q. Xue is supported by the Natural Science Foundation of China (Grant No. 62302214).


\appendix

\subsection{Implementation}
\subsubsection{Network structure}

We use the open-source implementation \cite{Seno2022} for selected offline RL algorithms, configurations like hyper-parameters, discount factor, optimizer and network architecture are remain the same as \cite{Gong2025} in the three involved MuJoCo tasks. For the Pointmaze tasks, we outline the network structure of models trained with distinct offline RL algorithms in Table \ref{tab:agent configurations}. We set the batch size as 256 in experiments, and the unlearning process utilizes the same learning rate in training original models.

\begin{table}[htbp]
	\centering
	\caption{Model configurations in Pointmaze experiments (Act: Activation, LR: Learning Rate), Adam optimizer is used for all components.}
	\label{tab:agent configurations}
	\footnotesize
	\setlength{\tabcolsep}{1pt}

	\renewcommand{\tabularxcolumn}[1]{m{#1}}
	\newcolumntype{C}{>{\centering\arraybackslash}X}

	\begin{tabularx}{\columnwidth}{c C C C}
		\toprule
		Algorithm & Critic & Actor & Imitator \\
		\midrule
		BCQ   & Units: [400,300]\newline Act: ReLU\newline LR: 1e-3 &Same as critic &Units: [750,750]\newline Act: ReLU\newline LR: 1e-3 \\
		\midrule
		BEAR  & Units: [256,256]\newline Act: ReLU\newline LR: 3e-4 &Same as critic\newline LR: 1e-4 &Units: [750,750]\newline Act: ReLU\newline LR: 3e-4 \\
		\midrule
		CQL   & Units: [256,256,256]\newline Act: ReLU\newline LR: 3e-4 &Same as critic\newline LR: 1e-4 & -- \\
		\midrule
		IQL   & Units: [256,256,256]\newline Act: ReLU\newline LR: 3e-4 &Same as critic\newline LR: 1e-4 & -- \\
		\midrule
		PLAS-P& Units: [400,300]\newline Act: ReLU\newline LR: 1e-3 &Same as critic\newline LR: 1e-4 &Units: [750,750]\newline Act: ReLU\newline LR: 1e-4 \\
		\midrule
		TD3+BC& Units: [256,256,256]\newline Act: ReLU\newline LR: 3e-4 &Same as critic\newline LR: 1e-4 & -- \\
		\bottomrule
	\end{tabularx}
\end{table}

\subsubsection{Dataset structure}

\begin{figure}[htbp!]
	\centering
	\includegraphics[width=0.48\textwidth]{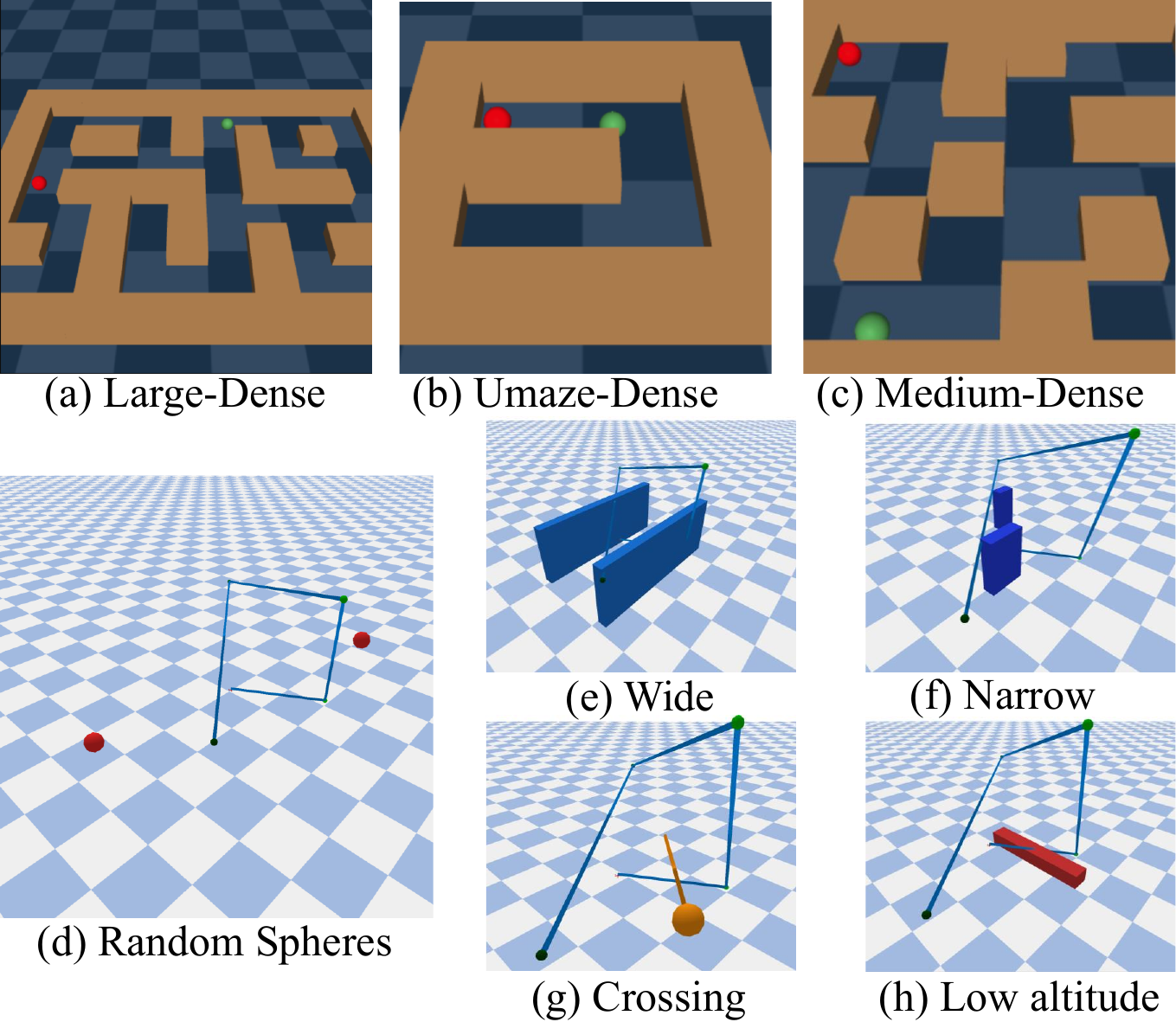}%
	\centering
	\caption{Illustrations of environments considered in environment-level unlearning tasks. (a)-(c) are used in Pointmaze tasks, (d)-(h) are used in Quad-X tasks.}
	\label{fig: exp overview}
\end{figure}

We provide illustrations of involved environments in Fig. \ref{fig: exp overview}. We outline the structure of tasks used for evaluation in Table \ref{tab:task structure}, and the corresponding dataset configurations in Table \ref{tab:dataset structure}. Three datasets in Pointmaze experiments are collected from separate maps, which different layouts, with reward signal set to dense and a PD controller as the behavior policy. In MuJoCo tasks, the pre-trained policy used for collecting data is indicated by the ``expert'' or ``medium'' in the datasets' names. For Quad-X tasks, we train an SAC policy with 5M steps of interactions with involved environments. The SAC policy is then used to collect demonstrations  for offline RL tasks.

\begin{table}[htbp!]
	\centering
	\caption{Task structures (Note: All environments feature a continuous action space)}
	\label{tab:task structure}
	\setlength{\tabcolsep}{1pt}
	\begin{tabular}{c c c c c}
		\toprule
		Environment & Task & Obs. Dim. & Action Shape & Task Type \\
		\midrule
		Pointmaze               & --           & 8  & 2 & Navigation \\
		\midrule
		Quad-X & -- &77 &4 & UAV Navigation\\
		\midrule
		& Hopper       & 11 & 3 & Robotic Control \\
		\cmidrule{2-5}    MuJoCo      & Half-Cheetah & 17 & 6 & Robotic Control \\
		\cmidrule{2-5}          & Walker2D     & 17 & 6 & Robotic Control \\
		\bottomrule
	\end{tabular}
\end{table}

\begin{table}[htbp!]
	\centering
	\setlength{\tabcolsep}{1pt}
	\caption{Dataset structure}
	\label{tab:dataset structure}
	\begin{tabular}{cccc}
		\toprule
		Benchmark & Dataset & Total Steps & Episodes \\
		\midrule

		& \texttt{large-dense-v2} & 1M & 3360 \\
		\cmidrule{2-4}
		Pointmaze	& \texttt{umaze-dense-v2} & 1M & 13210 \\
		\cmidrule{2-4}
		& \texttt{medium-dense-v2} & 1M & 4752 \\
		\midrule
		& \texttt{random-spheres-v0} & 200k & 674 \\
		\cmidrule{2-4}
		& \texttt{wide-v0} & 200k & 665 \\
		\cmidrule{2-4}
		Quad-X	& \texttt{narrow-v0} & 200k & 667 \\
		\cmidrule{2-4}
		& \texttt{crossing-v0} & 200k & 676 \\
		\cmidrule{2-4}
		& \texttt{low-altitude-v0} & 200k & 684 \\
		\midrule
		\multirow{2}{*}{Half-Cheetah}
		& \texttt{expert-v0} & 1M & 1000 \\
		\cmidrule{2-4}
		& \texttt{medium-v0} & 1M & 1000 \\
		\midrule
		\multirow{2}{*}{Hopper}
		& \texttt{expert-v0} & 1M & 1086 \\
		\cmidrule{2-4}
		& \texttt{medium-v0} & 1M & 1327 \\
		\midrule
		Walker2D
		& \texttt{expert-v0} & 1M & 1000 \\
		\bottomrule
	\end{tabular}
\end{table}

\subsubsection{Implementation for SARAVI}
\label{sec:appendix:RAA impl}

The normalized advantages $\tilde{A}_\text{rel}$ in eq.(\ref{eq:stablization loss V2: Quantile matching}) are obtained by:
\begin{equation}
	\label{eq: normalization of Arel-with mean-std}
	\tilde{A}_\text{rel}(\bm{s}, \bm{a}) = \frac{A_\text{rel}(\bm{s}, \bm{a})-\text{mean}(A_\text{rel}(\mathcal{B}))}{\text{std}(A_\text{rel}(\mathcal{B}))+\epsilon} \text{,} (\bm{s},\bm{a})\sim \mathcal{B} \text{,}
\end{equation}
where $\mathcal{B}$ can be $\mathcal{B}_f$ or $\mathcal{B}_r$. For the quantile matching targets $p_c(\tilde{A}_{\text{rel}}(\mathcal{B}_f))$ and $p_c(\tilde{A}_{\text{rel}}(\mathcal{B}_r))$, we use the \verb|torch.quantile()| interface to compute, with $16$ quantiles to examine.

The dynamic hyper-parameters $\lambda_1, \lambda_2$ in eq.(\ref{eq:UDRU critic loss}) are set according to the $R_\text{std}(D_f)$ from eq.(\ref{eq:definition of R_std}), coupling with their base weights (1.0 for $L_\text{var-1}$, 0.5 for $L_{\text{sar}}$ and $L_{\text{var-2}}$ ) and the proportion of $D_f$ in the overall dataset $D$ (i.e., $ \text{num}(\text{trajectories in } D_f)\div \text{num}(\text{trajectories in } D) $).
\newpage
\subsection{Detailed experiment results}
\label{sec:appendix detail results}

\begin{table}[htbp!]
	\centering
	\caption{Statistical comparison between SARAVI and Finetune using one-sided Wilcoxon signed-rank tests on evaluation results, paired by seeds, algorithms and settings.}
	\label{tab:statistical test with Finetune}
	\setlength{\tabcolsep}{1mm}
	\begin{tabular}{lccc}
		\toprule
		Task-Metric
		& \makecell{Mean\\ Improvement}
		& \makecell{Median\\ Improvement}
		& $p$-value
		\\
		\midrule
		Pointmaze-Policy
		& 5.45 & 0.11 & $<$0.0001   \\
		Pointmaze-Critic
		& 0.85 & 0.04 & 0.0042  \\
		\midrule
		Quad-X-Policy
		& 39.55 & 1.41 & 0.0019  \\
		Quad-X-Critic
		& 3.04 & 0.47 & $<$0.0001  \\
		\midrule
		HalfCheetah-Policy
		& 0.65 & -0.97 & 0.4711  \\
		HalfCheetah-Critic
		& 1.80 & 0.17 & 0.1431  \\
		\midrule
		Hopper-Policy
		& 0.76 & 0.76 & 0.02  \\
		Hopper-Critic
		& 0.07 & -0.05 & 0.4670  \\
		\midrule
		Walker2D-Policy
		& 0.02 & -0.05 & 0.6343  \\
		Walker2D-Critic
		& 0.05 & -0.03 & 0.4231  \\
		\bottomrule
	\end{tabular}

\end{table}

We additionally conduct statistical comparisons between SARAVI and Finetune in Table \ref{tab:statistical test with Finetune}, which support the observations discussed in the main text.
In Table \ref{tab: rollout gap}, we report the mean score gap and the corresponding standard deviations in rollout.

For critic distances and policy distances,  we report the mean results and the 95\% bootstrapped confidence intervals over five seeds, as Table \ref{tab:critic distance} and \ref{tab:policy distance}.

\begin{table}[!htbp]
	\centering
	\caption{Mean rollout gaps and standard deviations (in parentheses).}
	\label{tab: rollout gap}
	{\footnotesize\bfseries BCQ}\par
	\setlength{\tabcolsep}{1.0mm}
	\resizebox{\columnwidth}{!}{%
		\begin{tabular}{lccccc}
			\toprule
			Setting & Rnd.Rew. & Neg.Rew. & TrajDeleter & Finetune & SARAVI(Ours) \\
			\midrule
			\multirow{2}{*}{P-env-\textcircled{1}-F} & 89.64 & \textbf{79.54} & 84.53 & 119.33 & \underline{82.32} \\
			& {\scriptsize $(\pm\,56.39)$} & {\scriptsize $(\pm\,57.55)$} & {\scriptsize $(\pm\,54.12)$} & {\scriptsize $(\pm\,101.20)$} & {\scriptsize $(\pm\,62.50)$} \\
			\multirow{2}{*}{P-env-\textcircled{1}-R} & 61.90 & 57.79 & 57.76 & \textbf{41.24} & \underline{46.10} \\
			& {\scriptsize $(\pm\,54.49)$} & {\scriptsize $(\pm\,70.60)$} & {\scriptsize $(\pm\,55.45)$} & {\scriptsize $(\pm\,49.63)$} & {\scriptsize $(\pm\,47.53)$} \\
			\multirow{2}{*}{P-env-\textcircled{2}-F} & \underline{120.30} & \textbf{118.21} & 124.10 & 125.10 & 125.65 \\
			& {\scriptsize $(\pm\,31.11)$} & {\scriptsize $(\pm\,31.08)$} & {\scriptsize $(\pm\,36.22)$} & {\scriptsize $(\pm\,31.23)$} & {\scriptsize $(\pm\,28.11)$} \\
			\multirow{2}{*}{P-env-\textcircled{2}-R} & 59.01 & \textbf{33.99} & \underline{39.09} & 53.26 & 63.30 \\
			& {\scriptsize $(\pm\,58.89)$} & {\scriptsize $(\pm\,30.50)$} & {\scriptsize $(\pm\,24.41)$} & {\scriptsize $(\pm\,47.23)$} & {\scriptsize $(\pm\,85.72)$} \\
			\multirow{2}{*}{P-ins-\textcircled{3}} & 46.82 & 42.24 & 53.58 & \underline{41.32} & \textbf{40.23} \\
			& {\scriptsize $(\pm\,37.51)$} & {\scriptsize $(\pm\,48.25)$} & {\scriptsize $(\pm\,44.30)$} & {\scriptsize $(\pm\,38.98)$} & {\scriptsize $(\pm\,26.02)$} \\
			\multirow{2}{*}{Q-env-\textcircled{1}-F} & 69.96 & 71.20 & \underline{69.27} & 69.92 & \textbf{66.61} \\
			& {\scriptsize $(\pm\,8.77)$} & {\scriptsize $(\pm\,11.34)$} & {\scriptsize $(\pm\,9.50)$} & {\scriptsize $(\pm\,9.67)$} & {\scriptsize $(\pm\,11.34)$} \\
			\multirow{2}{*}{Q-env-\textcircled{1}-R} & 15.64 & \underline{15.37} & 16.50 & \textbf{15.00} & 16.69 \\
			& {\scriptsize $(\pm\,14.13)$} & {\scriptsize $(\pm\,14.18)$} & {\scriptsize $(\pm\,13.49)$} & {\scriptsize $(\pm\,16.01)$} & {\scriptsize $(\pm\,16.34)$} \\
			\multirow{2}{*}{Q-env-\textcircled{2}-F} & \underline{22.84} & 24.07 & 24.50 & 23.69 & \textbf{21.06} \\
			& {\scriptsize $(\pm\,19.79)$} & {\scriptsize $(\pm\,14.04)$} & {\scriptsize $(\pm\,14.08)$} & {\scriptsize $(\pm\,10.90)$} & {\scriptsize $(\pm\,13.92)$} \\
			\multirow{2}{*}{Q-env-\textcircled{2}-R} & 11.78 & \underline{9.66} & 10.94 & 10.99 & \textbf{9.56} \\
			& {\scriptsize $(\pm\,12.65)$} & {\scriptsize $(\pm\,11.81)$} & {\scriptsize $(\pm\,12.75)$} & {\scriptsize $(\pm\,10.72)$} & {\scriptsize $(\pm\,9.71)$} \\
			\multirow{2}{*}{HC-ins-\textcircled{1}} & 2204.33 & 2358.85 & 2753.95 & \underline{2158.65} & \textbf{1989.26} \\
			& {\scriptsize $(\pm\,2903.63)$} & {\scriptsize $(\pm\,1524.65)$} & {\scriptsize $(\pm\,1615.08)$} & {\scriptsize $(\pm\,1348.03)$} & {\scriptsize $(\pm\,1598.76)$} \\
			\multirow{2}{*}{HC-ins-\textcircled{2}} & 1606.81 & \underline{1068.99} & 1234.25 & 1431.36 & \textbf{457.65} \\
			& {\scriptsize $(\pm\,1406.85)$} & {\scriptsize $(\pm\,1170.99)$} & {\scriptsize $(\pm\,926.51)$} & {\scriptsize $(\pm\,1061.28)$} & {\scriptsize $(\pm\,331.85)$} \\
			\multirow{2}{*}{HO-ins} & \underline{641.23} & 1115.70 & 1132.27 & 929.07 & \textbf{609.57} \\
			& {\scriptsize $(\pm\,355.56)$} & {\scriptsize $(\pm\,957.70)$} & {\scriptsize $(\pm\,457.78)$} & {\scriptsize $(\pm\,522.87)$} & {\scriptsize $(\pm\,929.59)$} \\
			\multirow{2}{*}{W-ins} & 2228.16 & \textbf{1361.49} & 2112.77 & \underline{1998.03} & 2024.01 \\
			& {\scriptsize $(\pm\,886.06)$} & {\scriptsize $(\pm\,1597.39)$} & {\scriptsize $(\pm\,869.89)$} & {\scriptsize $(\pm\,1770.50)$} & {\scriptsize $(\pm\,1793.37)$} \\
			\bottomrule
		\end{tabular}
	}
\end{table}

\begin{table}[!htbp]
	\centering
	{\footnotesize\bfseries Table~\ref{tab: rollout gap} (continued): BEAR}\par
	\setlength{\tabcolsep}{1.0mm}
	\resizebox{\columnwidth}{!}{%
		\begin{tabular}{lccccc}
			\toprule
			Setting & Rnd.Rew. & Neg.Rew. & TrajDeleter & Finetune & SARAVI(Ours) \\
			\midrule
			\multirow{2}{*}{P-env-\textcircled{1}-F} & 187.88 & 206.33 & 182.65 & \underline{132.18} & \textbf{92.35} \\
			& {\scriptsize $(\pm\,77.64)$} & {\scriptsize $(\pm\,58.68)$} & {\scriptsize $(\pm\,89.92)$} & {\scriptsize $(\pm\,109.96)$} & {\scriptsize $(\pm\,101.07)$} \\
			\multirow{2}{*}{P-env-\textcircled{1}-R} & 30.13 & \underline{24.03} & \textbf{17.67} & 33.26 & 30.37 \\
			& {\scriptsize $(\pm\,30.94)$} & {\scriptsize $(\pm\,18.35)$} & {\scriptsize $(\pm\,15.31)$} & {\scriptsize $(\pm\,32.83)$} & {\scriptsize $(\pm\,29.26)$} \\
			\multirow{2}{*}{P-env-\textcircled{2}-F} & 134.10 & \underline{132.35} & \textbf{126.42} & 137.70 & 135.82 \\
			& {\scriptsize $(\pm\,7.21)$} & {\scriptsize $(\pm\,9.69)$} & {\scriptsize $(\pm\,10.42)$} & {\scriptsize $(\pm\,6.36)$} & {\scriptsize $(\pm\,8.25)$} \\
			\multirow{2}{*}{P-env-\textcircled{2}-R} & \underline{58.51} & 64.99 & 85.14 & \textbf{55.83} & 59.47 \\
			& {\scriptsize $(\pm\,34.56)$} & {\scriptsize $(\pm\,51.21)$} & {\scriptsize $(\pm\,50.44)$} & {\scriptsize $(\pm\,34.40)$} & {\scriptsize $(\pm\,34.51)$} \\
			\multirow{2}{*}{P-ins-\textcircled{3}} & \underline{33.95} & 45.66 & 44.75 & \textbf{32.76} & 45.77 \\
			& {\scriptsize $(\pm\,36.01)$} & {\scriptsize $(\pm\,68.01)$} & {\scriptsize $(\pm\,43.67)$} & {\scriptsize $(\pm\,36.77)$} & {\scriptsize $(\pm\,56.86)$} \\
			\multirow{2}{*}{HC-ins-\textcircled{1}} & 962.56 & \underline{601.02} & 2394.27 & \textbf{455.31} & 1247.04 \\
			& {\scriptsize $(\pm\,483.10)$} & {\scriptsize $(\pm\,403.85)$} & {\scriptsize $(\pm\,2485.41)$} & {\scriptsize $(\pm\,189.34)$} & {\scriptsize $(\pm\,768.86)$} \\
			\multirow{2}{*}{HC-ins-\textcircled{2}} & 901.68 & \underline{707.48} & 2036.25 & \textbf{686.97} & 1258.85 \\
			& {\scriptsize $(\pm\,532.91)$} & {\scriptsize $(\pm\,884.47)$} & {\scriptsize $(\pm\,1228.91)$} & {\scriptsize $(\pm\,599.23)$} & {\scriptsize $(\pm\,1032.37)$} \\
			\multirow{2}{*}{W-ins} & 42.29 & \underline{27.55} & 33.04 & 29.42 & \textbf{16.93} \\
			& {\scriptsize $(\pm\,26.78)$} & {\scriptsize $(\pm\,18.15)$} & {\scriptsize $(\pm\,4.14)$} & {\scriptsize $(\pm\,19.03)$} & {\scriptsize $(\pm\,11.73)$} \\
			\bottomrule
		\end{tabular}
	}
\end{table}

\begin{table}[!htbp]
	\centering
	{\footnotesize\bfseries Table~\ref{tab: rollout gap} (continued): CQL}\par
	\setlength{\tabcolsep}{1.0mm}
	\resizebox{\columnwidth}{!}{%
		\begin{tabular}{lccccc}
			\toprule
			Setting & Rnd.Rew. & Neg.Rew. & TrajDeleter & Finetune & SARAVI(Ours) \\
			\midrule
			\multirow{2}{*}{P-env-\textcircled{1}-F} & 30.22 & 24.00 & \textbf{12.06} & \underline{15.52} & 36.43 \\
			& {\scriptsize $(\pm\,21.34)$} & {\scriptsize $(\pm\,19.08)$} & {\scriptsize $(\pm\,14.27)$} & {\scriptsize $(\pm\,13.93)$} & {\scriptsize $(\pm\,41.58)$} \\
			\multirow{2}{*}{P-env-\textcircled{1}-R} & 23.23 & \underline{19.99} & \textbf{17.30} & 22.10 & 26.85 \\
			& {\scriptsize $(\pm\,23.42)$} & {\scriptsize $(\pm\,18.14)$} & {\scriptsize $(\pm\,16.72)$} & {\scriptsize $(\pm\,18.81)$} & {\scriptsize $(\pm\,24.48)$} \\
			\multirow{2}{*}{P-env-\textcircled{2}-F} & 155.16 & 156.94 & 155.01 & \textbf{153.75} & \underline{154.22} \\
			& {\scriptsize $(\pm\,13.11)$} & {\scriptsize $(\pm\,14.54)$} & {\scriptsize $(\pm\,11.24)$} & {\scriptsize $(\pm\,13.50)$} & {\scriptsize $(\pm\,11.32)$} \\
			\multirow{2}{*}{P-env-\textcircled{2}-R} & \textbf{32.28} & 48.72 & \underline{36.77} & 44.23 & 55.76 \\
			& {\scriptsize $(\pm\,27.94)$} & {\scriptsize $(\pm\,46.43)$} & {\scriptsize $(\pm\,32.73)$} & {\scriptsize $(\pm\,35.79)$} & {\scriptsize $(\pm\,37.42)$} \\
			\multirow{2}{*}{P-ins-\textcircled{3}} & \underline{25.49} & 27.30 & 26.09 & \textbf{23.05} & 26.93 \\
			& {\scriptsize $(\pm\,29.45)$} & {\scriptsize $(\pm\,31.74)$} & {\scriptsize $(\pm\,25.24)$} & {\scriptsize $(\pm\,21.96)$} & {\scriptsize $(\pm\,34.91)$} \\
			\bottomrule
		\end{tabular}
	}
\end{table}

\begin{table}[!htbp]
	\centering
	{\footnotesize\bfseries Table~\ref{tab: rollout gap} (continued): IQL}\par
	\setlength{\tabcolsep}{1.0mm}
	\resizebox{\columnwidth}{!}{%
		\begin{tabular}{lccccc}
			\toprule
			Setting & Rnd.Rew. & Neg.Rew. & TrajDeleter & Finetune & SARAVI(Ours) \\
			\midrule
			\multirow{2}{*}{P-env-\textcircled{1}-F} & 142.25 & 143.74 & 120.90 & \underline{111.53} & \textbf{79.04} \\
			& {\scriptsize $(\pm\,55.74)$} & {\scriptsize $(\pm\,55.12)$} & {\scriptsize $(\pm\,62.58)$} & {\scriptsize $(\pm\,34.54)$} & {\scriptsize $(\pm\,49.49)$} \\
			\multirow{2}{*}{P-env-\textcircled{1}-R} & 45.06 & 40.25 & \underline{32.05} & 42.53 & \textbf{29.46} \\
			& {\scriptsize $(\pm\,33.02)$} & {\scriptsize $(\pm\,30.29)$} & {\scriptsize $(\pm\,20.77)$} & {\scriptsize $(\pm\,23.16)$} & {\scriptsize $(\pm\,22.91)$} \\
			\multirow{2}{*}{P-env-\textcircled{2}-F} & \underline{39.24} & \textbf{32.98} & 39.39 & 43.35 & 45.14 \\
			& {\scriptsize $(\pm\,37.11)$} & {\scriptsize $(\pm\,36.39)$} & {\scriptsize $(\pm\,36.44)$} & {\scriptsize $(\pm\,30.31)$} & {\scriptsize $(\pm\,30.81)$} \\
			\multirow{2}{*}{P-env-\textcircled{2}-R} & \underline{30.83} & 38.94 & \textbf{30.64} & 45.46 & 49.19 \\
			& {\scriptsize $(\pm\,28.25)$} & {\scriptsize $(\pm\,24.75)$} & {\scriptsize $(\pm\,20.86)$} & {\scriptsize $(\pm\,36.07)$} & {\scriptsize $(\pm\,33.33)$} \\
			\multirow{2}{*}{P-ins-\textcircled{3}} & \textbf{34.62} & 41.22 & 38.84 & 40.21 & \underline{37.40} \\
			& {\scriptsize $(\pm\,31.67)$} & {\scriptsize $(\pm\,27.40)$} & {\scriptsize $(\pm\,35.03)$} & {\scriptsize $(\pm\,30.88)$} & {\scriptsize $(\pm\,29.49)$} \\
			\multirow{2}{*}{Q-env-\textcircled{1}-F} & \underline{24.13} & 27.01 & 33.06 & \textbf{22.72} & 24.37 \\
			& {\scriptsize $(\pm\,8.16)$} & {\scriptsize $(\pm\,19.04)$} & {\scriptsize $(\pm\,23.05)$} & {\scriptsize $(\pm\,20.90)$} & {\scriptsize $(\pm\,22.25)$} \\
			\multirow{2}{*}{Q-env-\textcircled{1}-R} & \textbf{68.42} & 71.28 & \underline{68.51} & 70.79 & 73.42 \\
			& {\scriptsize $(\pm\,28.18)$} & {\scriptsize $(\pm\,29.13)$} & {\scriptsize $(\pm\,26.30)$} & {\scriptsize $(\pm\,30.60)$} & {\scriptsize $(\pm\,29.01)$} \\
			\multirow{2}{*}{Q-env-\textcircled{2}-F} & \underline{30.88} & 37.18 & 31.15 & 34.84 & \textbf{23.31} \\
			& {\scriptsize $(\pm\,14.12)$} & {\scriptsize $(\pm\,21.65)$} & {\scriptsize $(\pm\,14.61)$} & {\scriptsize $(\pm\,11.58)$} & {\scriptsize $(\pm\,14.72)$} \\
			\multirow{2}{*}{Q-env-\textcircled{2}-R} & 30.62 & 29.81 & 26.83 & \underline{26.14} & \textbf{23.12} \\
			& {\scriptsize $(\pm\,24.62)$} & {\scriptsize $(\pm\,18.67)$} & {\scriptsize $(\pm\,19.90)$} & {\scriptsize $(\pm\,19.51)$} & {\scriptsize $(\pm\,16.05)$} \\
			\multirow{2}{*}{HC-ins-\textcircled{1}} & \textbf{1200.75} & \underline{1270.39} & 1816.62 & 1308.46 & 1385.66 \\
			& {\scriptsize $(\pm\,937.25)$} & {\scriptsize $(\pm\,989.07)$} & {\scriptsize $(\pm\,1270.76)$} & {\scriptsize $(\pm\,890.81)$} & {\scriptsize $(\pm\,1650.11)$} \\
			\multirow{2}{*}{HC-ins-\textcircled{2}} & 373.15 & \textbf{340.15} & 691.12 & 786.67 & \underline{340.24} \\
			& {\scriptsize $(\pm\,237.75)$} & {\scriptsize $(\pm\,319.97)$} & {\scriptsize $(\pm\,636.27)$} & {\scriptsize $(\pm\,573.93)$} & {\scriptsize $(\pm\,239.65)$} \\
			\multirow{2}{*}{HO-ins} & \underline{581.29} & \textbf{515.45} & 840.75 & 771.24 & 877.11 \\
			& {\scriptsize $(\pm\,369.75)$} & {\scriptsize $(\pm\,697.82)$} & {\scriptsize $(\pm\,600.82)$} & {\scriptsize $(\pm\,575.03)$} & {\scriptsize $(\pm\,544.53)$} \\
			\multirow{2}{*}{W-ins} & 1758.04 & 2537.89 & 2376.63 & \underline{1447.38} & \textbf{903.99} \\
			& {\scriptsize $(\pm\,1348.33)$} & {\scriptsize $(\pm\,1405.65)$} & {\scriptsize $(\pm\,1990.29)$} & {\scriptsize $(\pm\,783.99)$} & {\scriptsize $(\pm\,603.69)$} \\
			\bottomrule
		\end{tabular}
	}
\end{table}

\begin{table}[!htbp]
	\centering
	{\footnotesize\bfseries Table~\ref{tab: rollout gap} (continued): PLASP}\par
	\setlength{\tabcolsep}{1.0mm}
	\resizebox{\columnwidth}{!}{%
		\begin{tabular}{lccccc}
			\toprule
			Setting & Rnd.Rew. & Neg.Rew. & TrajDeleter & Finetune & SARAVI(Ours) \\
			\midrule
			\multirow{2}{*}{P-env-\textcircled{1}-F} & 76.96 & \underline{40.36} & 60.70 & \textbf{30.41} & 41.18 \\
			& {\scriptsize $(\pm\,46.00)$} & {\scriptsize $(\pm\,35.14)$} & {\scriptsize $(\pm\,55.28)$} & {\scriptsize $(\pm\,21.63)$} & {\scriptsize $(\pm\,24.71)$} \\
			\multirow{2}{*}{P-env-\textcircled{1}-R} & 52.05 & 49.30 & 56.51 & \underline{46.36} & \textbf{45.15} \\
			& {\scriptsize $(\pm\,50.03)$} & {\scriptsize $(\pm\,47.18)$} & {\scriptsize $(\pm\,45.38)$} & {\scriptsize $(\pm\,45.19)$} & {\scriptsize $(\pm\,34.44)$} \\
			\multirow{2}{*}{P-env-\textcircled{2}-F} & 22.08 & \textbf{20.35} & \underline{21.32} & 28.19 & 23.75 \\
			& {\scriptsize $(\pm\,19.80)$} & {\scriptsize $(\pm\,19.59)$} & {\scriptsize $(\pm\,20.88)$} & {\scriptsize $(\pm\,24.01)$} & {\scriptsize $(\pm\,22.05)$} \\
			\multirow{2}{*}{P-env-\textcircled{2}-R} & 52.37 & \textbf{37.14} & 58.02 & \underline{44.05} & 51.55 \\
			& {\scriptsize $(\pm\,36.96)$} & {\scriptsize $(\pm\,36.87)$} & {\scriptsize $(\pm\,53.24)$} & {\scriptsize $(\pm\,37.03)$} & {\scriptsize $(\pm\,42.64)$} \\
			\multirow{2}{*}{P-ins-\textcircled{3}} & \textbf{27.68} & 30.97 & 37.65 & \underline{30.56} & 31.66 \\
			& {\scriptsize $(\pm\,18.51)$} & {\scriptsize $(\pm\,19.34)$} & {\scriptsize $(\pm\,27.56)$} & {\scriptsize $(\pm\,25.58)$} & {\scriptsize $(\pm\,24.22)$} \\
			\multirow{2}{*}{HC-ins-\textcircled{1}} & 2314.82 & 3364.61 & \underline{2229.22} & 3493.81 & \textbf{1583.18} \\
			& {\scriptsize $(\pm\,1740.74)$} & {\scriptsize $(\pm\,2073.36)$} & {\scriptsize $(\pm\,1979.97)$} & {\scriptsize $(\pm\,1427.03)$} & {\scriptsize $(\pm\,1076.25)$} \\
			\multirow{2}{*}{HC-ins-\textcircled{2}} & \textbf{2614.95} & 2722.10 & \underline{2690.90} & 2854.55 & 3782.15 \\
			& {\scriptsize $(\pm\,2214.90)$} & {\scriptsize $(\pm\,2033.39)$} & {\scriptsize $(\pm\,2549.39)$} & {\scriptsize $(\pm\,2715.00)$} & {\scriptsize $(\pm\,1974.58)$} \\
			\multirow{2}{*}{W-ins} & 493.19 & 889.02 & 140.70 & \underline{35.31} & \textbf{23.87} \\
			& {\scriptsize $(\pm\,232.80)$} & {\scriptsize $(\pm\,1488.26)$} & {\scriptsize $(\pm\,112.06)$} & {\scriptsize $(\pm\,35.14)$} & {\scriptsize $(\pm\,14.51)$} \\
			\bottomrule
		\end{tabular}
	}
\end{table}

\begin{table}[!htbp]
	\centering
	{\footnotesize\bfseries Table~\ref{tab: rollout gap} (continued): TD3+BC}\par
	\setlength{\tabcolsep}{1.0mm}
	\resizebox{\columnwidth}{!}{%
		\begin{tabular}{lccccc}
			\toprule
			Setting & Rnd.Rew. & Neg.Rew. & TrajDeleter & Finetune & SARAVI(Ours) \\
			\midrule
			\multirow{2}{*}{P-env-\textcircled{1}-F} & 214.90 & 217.14 & \underline{193.44} & 195.08 & \textbf{132.71} \\
			& {\scriptsize $(\pm\,59.00)$} & {\scriptsize $(\pm\,76.49)$} & {\scriptsize $(\pm\,45.17)$} & {\scriptsize $(\pm\,63.40)$} & {\scriptsize $(\pm\,57.03)$} \\
			\multirow{2}{*}{P-env-\textcircled{1}-R} & 40.63 & \textbf{27.89} & 35.59 & 39.28 & \underline{30.04} \\
			& {\scriptsize $(\pm\,31.65)$} & {\scriptsize $(\pm\,27.33)$} & {\scriptsize $(\pm\,38.02)$} & {\scriptsize $(\pm\,36.98)$} & {\scriptsize $(\pm\,28.02)$} \\
			\multirow{2}{*}{P-env-\textcircled{2}-F} & \underline{80.56} & \textbf{79.55} & 82.66 & 87.77 & 87.67 \\
			& {\scriptsize $(\pm\,22.92)$} & {\scriptsize $(\pm\,17.56)$} & {\scriptsize $(\pm\,14.31)$} & {\scriptsize $(\pm\,16.30)$} & {\scriptsize $(\pm\,20.99)$} \\
			\multirow{2}{*}{P-env-\textcircled{2}-R} & \underline{36.96} & 83.76 & 51.86 & 56.32 & \textbf{32.71} \\
			& {\scriptsize $(\pm\,17.06)$} & {\scriptsize $(\pm\,56.80)$} & {\scriptsize $(\pm\,53.02)$} & {\scriptsize $(\pm\,61.15)$} & {\scriptsize $(\pm\,43.69)$} \\
			\multirow{2}{*}{P-ins-\textcircled{3}} & \underline{36.73} & 46.85 & \textbf{32.83} & 37.56 & 36.86 \\
			& {\scriptsize $(\pm\,32.67)$} & {\scriptsize $(\pm\,38.74)$} & {\scriptsize $(\pm\,25.35)$} & {\scriptsize $(\pm\,26.52)$} & {\scriptsize $(\pm\,37.80)$} \\
			\multirow{2}{*}{Q-env-\textcircled{1}-F} & \underline{38.05} & 43.39 & 40.92 & 41.79 & \textbf{37.77} \\
			& {\scriptsize $(\pm\,21.87)$} & {\scriptsize $(\pm\,28.95)$} & {\scriptsize $(\pm\,24.83)$} & {\scriptsize $(\pm\,28.40)$} & {\scriptsize $(\pm\,22.00)$} \\
			\multirow{2}{*}{Q-env-\textcircled{1}-R} & \underline{19.16} & 20.06 & 20.39 & 19.32 & \textbf{14.92} \\
			& {\scriptsize $(\pm\,12.91)$} & {\scriptsize $(\pm\,15.12)$} & {\scriptsize $(\pm\,14.24)$} & {\scriptsize $(\pm\,12.32)$} & {\scriptsize $(\pm\,11.27)$} \\
			\multirow{2}{*}{Q-env-\textcircled{2}-F} & 28.71 & \underline{23.19} & \textbf{22.15} & 27.04 & 24.91 \\
			& {\scriptsize $(\pm\,25.16)$} & {\scriptsize $(\pm\,24.95)$} & {\scriptsize $(\pm\,21.25)$} & {\scriptsize $(\pm\,26.99)$} & {\scriptsize $(\pm\,15.12)$} \\
			\multirow{2}{*}{Q-env-\textcircled{2}-R} & 25.96 & 25.45 & \underline{23.94} & 24.36 & \textbf{21.62} \\
			& {\scriptsize $(\pm\,21.54)$} & {\scriptsize $(\pm\,17.89)$} & {\scriptsize $(\pm\,23.73)$} & {\scriptsize $(\pm\,20.09)$} & {\scriptsize $(\pm\,20.43)$} \\
			\multirow{2}{*}{HC-ins-\textcircled{1}} & 938.05 & 1158.20 & 1129.77 & \textbf{680.17} & \underline{683.72} \\
			& {\scriptsize $(\pm\,600.66)$} & {\scriptsize $(\pm\,723.86)$} & {\scriptsize $(\pm\,742.56)$} & {\scriptsize $(\pm\,576.20)$} & {\scriptsize $(\pm\,490.53)$} \\
			\multirow{2}{*}{HC-ins-\textcircled{2}} & 942.65 & \underline{857.37} & 1067.94 & \textbf{664.97} & 1335.64 \\
			& {\scriptsize $(\pm\,461.78)$} & {\scriptsize $(\pm\,1357.94)$} & {\scriptsize $(\pm\,659.23)$} & {\scriptsize $(\pm\,453.80)$} & {\scriptsize $(\pm\,985.01)$} \\
			\multirow{2}{*}{HO-ins} & \underline{541.21} & 834.98 & \textbf{370.11} & 708.84 & 736.93 \\
			& {\scriptsize $(\pm\,609.39)$} & {\scriptsize $(\pm\,515.53)$} & {\scriptsize $(\pm\,145.81)$} & {\scriptsize $(\pm\,495.21)$} & {\scriptsize $(\pm\,597.93)$} \\
			\multirow{2}{*}{W-ins} & 40.39 & \underline{26.96} & 30.63 & \textbf{25.21} & 67.09 \\
			& {\scriptsize $(\pm\,46.26)$} & {\scriptsize $(\pm\,26.31)$} & {\scriptsize $(\pm\,8.73)$} & {\scriptsize $(\pm\,16.54)$} & {\scriptsize $(\pm\,19.73)$} \\
			\bottomrule
		\end{tabular}
	}
\end{table}

\begin{table}[!htbp]
	\centering
	\caption{Critic distance and corresponding confidence intervals.}
	\label{tab:critic distance}
	{\footnotesize\bfseries BCQ}\par
	\setlength{\tabcolsep}{1.0mm}
	\resizebox{\columnwidth}{!}{%
		\begin{tabular}{lccccc}
			\toprule
			Setting & Rnd.Rew. & Neg.Rew. & TrajDeleter & Finetune & SARAVI(Ours) \\
			\midrule
			\multirow{2}{*}{P-env-\textcircled{1}} & 8.87 & 3.85 & 3.97 & 4.54 & 4.39 \\
			& {\scriptsize [8.48, 9.29]} & {\scriptsize [3.67, 4.07]} & {\scriptsize [3.72, 4.26]} & {\scriptsize [4.18, 4.95]} & {\scriptsize [4.08, 4.75]} \\
			\multirow{2}{*}{P-env-\textcircled{2}} & 5.44 & 3.75 & 2.52 & 2.77 & 2.84 \\
			& {\scriptsize [4.54, 6.72]} & {\scriptsize [2.90, 4.45]} & {\scriptsize [2.24, 2.80]} & {\scriptsize [2.23, 3.42]} & {\scriptsize [2.28, 3.34]} \\
			\multirow{2}{*}{P-ins-\textcircled{3}} & 1.86 & 2.67 & 2.09 & 1.79 & 1.80 \\
			& {\scriptsize [1.79, 1.94]} & {\scriptsize [2.48, 2.92]} & {\scriptsize [1.93, 2.28]} & {\scriptsize [1.65, 1.92]} & {\scriptsize [1.67, 1.94]} \\
			\multirow{2}{*}{Q-env-\textcircled{1}} & 17.09 & 16.17 & 16.70 & 17.05 & 16.95 \\
			& {\scriptsize [15.77, 18.41]} & {\scriptsize [14.21, 18.14]} & {\scriptsize [14.95, 18.50]} & {\scriptsize [15.44, 18.65]} & {\scriptsize [15.34, 18.56]} \\
			\multirow{2}{*}{Q-env-\textcircled{2}} & 62.25 & 22.77 & 19.84 & 17.19 & 16.91 \\
			& {\scriptsize [54.20, 68.17]} & {\scriptsize [17.00, 31.43]} & {\scriptsize [14.39, 27.86]} & {\scriptsize [12.62, 24.23]} & {\scriptsize [12.36, 24.00]} \\
			\multirow{2}{*}{HC-ins-\textcircled{1}} & 76.40 & 444.32 & 126.13 & 82.68 & 83.90 \\
			& {\scriptsize [26.46, 131.53]} & {\scriptsize [372.08, 522.28]} & {\scriptsize [67.16, 195.92]} & {\scriptsize [36.33, 136.71]} & {\scriptsize [40.32, 138.03]} \\
			\multirow{2}{*}{HC-ins-\textcircled{2}} & 95.90 & 508.34 & 169.25 & 93.96 & 91.68 \\
			& {\scriptsize [66.74, 127.65]} & {\scriptsize [426.55, 581.03]} & {\scriptsize [115.77, 222.58]} & {\scriptsize [53.68, 138.08]} & {\scriptsize [51.00, 135.64]} \\
			\multirow{2}{*}{HO-ins} & 3.57 & 86.85 & 43.79 & 1.50 & 1.36 \\
			& {\scriptsize [2.71, 4.47]} & {\scriptsize [85.89, 87.85]} & {\scriptsize [42.86, 44.76]} & {\scriptsize [1.13, 2.08]} & {\scriptsize [1.19, 1.59]} \\
			\multirow{2}{*}{W-ins} & 8.39 & 67.93 & 40.62 & 1.55 & 1.32 \\
			& {\scriptsize [7.31, 9.79]} & {\scriptsize [67.24, 68.62]} & {\scriptsize [39.99, 41.26]} & {\scriptsize [1.10, 2.05]} & {\scriptsize [1.16, 1.57]} \\
			\bottomrule
		\end{tabular}
	}
\end{table}

\begin{table}[!htbp]
	\centering
	{\footnotesize\bfseries Table~\ref{tab:critic distance} (continued): BEAR}\par
	\setlength{\tabcolsep}{1.0mm}
	\resizebox{\columnwidth}{!}{%
		\begin{tabular}{lccccc}
			\toprule
			Setting & Rnd.Rew. & Neg.Rew. & TrajDeleter & Finetune & SARAVI(Ours) \\
			\midrule
			\multirow{2}{*}{P-env-\textcircled{1}} & 5.41 & 3.94 & 3.40 & 3.10 & 3.08 \\
			& {\scriptsize [5.27, 5.56]} & {\scriptsize [3.88, 4.00]} & {\scriptsize [3.31, 3.49]} & {\scriptsize [3.01, 3.18]} & {\scriptsize [3.00, 3.13]} \\
			\multirow{2}{*}{P-env-\textcircled{2}} & 12.95 & 4.52 & 6.59 & 8.39 & 8.01 \\
			& {\scriptsize [12.79, 13.11]} & {\scriptsize [4.41, 4.63]} & {\scriptsize [6.46, 6.71]} & {\scriptsize [8.18, 8.58]} & {\scriptsize [7.78, 8.21]} \\
			\multirow{2}{*}{P-ins-\textcircled{3}} & 0.86 & 2.02 & 1.22 & 0.65 & 0.75 \\
			& {\scriptsize [0.83, 0.90]} & {\scriptsize [1.98, 2.05]} & {\scriptsize [1.18, 1.26]} & {\scriptsize [0.61, 0.70]} & {\scriptsize [0.72, 0.80]} \\
			\multirow{2}{*}{HC-ins-\textcircled{1}} & 23.75 & 446.77 & 137.13 & 25.00 & 26.34 \\
			& {\scriptsize [18.83, 27.62]} & {\scriptsize [436.61, 456.94]} & {\scriptsize [125.54, 148.59]} & {\scriptsize [15.04, 34.95]} & {\scriptsize [16.78, 35.89]} \\
			\multirow{2}{*}{HC-ins-\textcircled{2}} & 28.29 & 518.05 & 166.69 & 18.03 & 19.57 \\
			& {\scriptsize [24.96, 31.43]} & {\scriptsize [509.72, 526.56]} & {\scriptsize [158.04, 174.16]} & {\scriptsize [12.48, 23.63]} & {\scriptsize [13.36, 25.77]} \\
			\multirow{2}{*}{W-ins} & 7.15 & 66.49 & 39.20 & 2.93 & 3.00 \\
			& {\scriptsize [6.18, 7.83]} & {\scriptsize [63.73, 68.30]} & {\scriptsize [36.51, 40.88]} & {\scriptsize [1.66, 5.22]} & {\scriptsize [1.64, 5.27]} \\
			\bottomrule
		\end{tabular}
	}
\end{table}

\begin{table}[!htbp]
	\centering
	{\footnotesize\bfseries Table~\ref{tab:critic distance} (continued): CQL}\par
	\setlength{\tabcolsep}{1.0mm}
	\resizebox{\columnwidth}{!}{%
		\begin{tabular}{lccccc}
			\toprule
			Setting & Rnd.Rew. & Neg.Rew. & TrajDeleter & Finetune & SARAVI(Ours) \\
			\midrule
			\multirow{2}{*}{P-env-\textcircled{1}} & 122.88 & 116.33 & 117.19 & 114.48 & 111.54 \\
			& {\scriptsize [110.68, 139.60]} & {\scriptsize [104.25, 133.10]} & {\scriptsize [104.65, 134.24]} & {\scriptsize [102.60, 130.67]} & {\scriptsize [100.21, 126.09]} \\
			\multirow{2}{*}{P-env-\textcircled{2}} & 103.72 & 88.57 & 87.59 & 76.79 & 65.99 \\
			& {\scriptsize [86.83, 122.70]} & {\scriptsize [72.45, 107.34]} & {\scriptsize [72.27, 105.55]} & {\scriptsize [61.76, 94.88]} & {\scriptsize [52.95, 82.98]} \\
			\multirow{2}{*}{P-ins-\textcircled{3}} & 25.38 & 28.46 & 27.57 & 25.01 & 24.32 \\
			& {\scriptsize [24.20, 26.40]} & {\scriptsize [26.32, 30.84]} & {\scriptsize [25.58, 29.73]} & {\scriptsize [23.22, 26.35]} & {\scriptsize [22.38, 26.34]} \\
			\bottomrule
		\end{tabular}
	}
\end{table}

\begin{table}[!htbp]
	\centering
	{\footnotesize\bfseries Table~\ref{tab:critic distance} (continued): IQL}\par
	\setlength{\tabcolsep}{1.0mm}
	\resizebox{\columnwidth}{!}{%
		\begin{tabular}{lccccc}
			\toprule
			Setting & Rnd.Rew. & Neg.Rew. & TrajDeleter & Finetune & SARAVI(Ours) \\
			\midrule
			\multirow{2}{*}{P-env-\textcircled{1}} & 4.57 & 4.16 & 3.51 & 3.05 & 2.97 \\
			& {\scriptsize [4.51, 4.64]} & {\scriptsize [4.12, 4.21]} & {\scriptsize [3.47, 3.55]} & {\scriptsize [3.00, 3.08]} & {\scriptsize [2.92, 3.02]} \\
			\multirow{2}{*}{P-env-\textcircled{2}} & 8.69 & 1.91 & 3.13 & 5.09 & 5.05 \\
			& {\scriptsize [8.43, 8.92]} & {\scriptsize [1.84, 1.97]} & {\scriptsize [2.91, 3.32]} & {\scriptsize [4.85, 5.29]} & {\scriptsize [4.74, 5.29]} \\
			\multirow{2}{*}{P-ins-\textcircled{3}} & 0.56 & 1.93 & 1.05 & 0.38 & 0.55 \\
			& {\scriptsize [0.53, 0.61]} & {\scriptsize [1.90, 1.95]} & {\scriptsize [1.03, 1.07]} & {\scriptsize [0.37, 0.39]} & {\scriptsize [0.54, 0.57]} \\
			\multirow{2}{*}{Q-env-\textcircled{1}} & 11.92 & 11.93 & 12.08 & 11.27 & 9.58 \\
			& {\scriptsize [11.39, 12.45]} & {\scriptsize [11.36, 12.57]} & {\scriptsize [11.49, 12.67]} & {\scriptsize [10.52, 11.99]} & {\scriptsize [8.68, 10.33]} \\
			\multirow{2}{*}{Q-env-\textcircled{2}} & 96.78 & 10.77 & 7.77 & 6.04 & 6.06 \\
			& {\scriptsize [95.08, 98.33]} & {\scriptsize [10.35, 11.16]} & {\scriptsize [7.58, 8.06]} & {\scriptsize [5.89, 6.20]} & {\scriptsize [5.84, 6.28]} \\
			\multirow{2}{*}{HC-ins-\textcircled{1}} & 19.54 & 465.82 & 152.76 & 7.12 & 7.74 \\
			& {\scriptsize [16.88, 22.17]} & {\scriptsize [462.30, 470.32]} & {\scriptsize [148.90, 155.90]} & {\scriptsize [5.72, 8.90]} & {\scriptsize [6.29, 9.14]} \\
			\multirow{2}{*}{HC-ins-\textcircled{2}} & 28.02 & 526.52 & 169.98 & 5.14 & 5.10 \\
			& {\scriptsize [26.59, 29.80]} & {\scriptsize [524.45, 527.94]} & {\scriptsize [168.03, 171.93]} & {\scriptsize [4.26, 6.03]} & {\scriptsize [4.50, 5.79]} \\
			\multirow{2}{*}{HO-ins} & 3.31 & 87.04 & 43.41 & 0.84 & 0.90 \\
			& {\scriptsize [2.83, 3.68]} & {\scriptsize [86.85, 87.22]} & {\scriptsize [43.12, 43.64]} & {\scriptsize [0.67, 1.06]} & {\scriptsize [0.73, 1.16]} \\
			\multirow{2}{*}{W-ins} & 6.96 & 67.24 & 39.83 & 1.03 & 1.46 \\
			& {\scriptsize [6.47, 7.51]} & {\scriptsize [66.40, 67.86]} & {\scriptsize [39.06, 40.42]} & {\scriptsize [0.79, 1.26]} & {\scriptsize [1.03, 1.98]} \\
			\bottomrule
		\end{tabular}
	}
\end{table}

\begin{table}[!htbp]
	\centering
	{\footnotesize\bfseries Table~\ref{tab:critic distance} (continued): PLASP}\par
	\setlength{\tabcolsep}{1.0mm}
	\resizebox{\columnwidth}{!}{%
		\begin{tabular}{lccccc}
			\toprule
			Setting & Rnd.Rew. & Neg.Rew. & TrajDeleter & Finetune & SARAVI(Ours) \\
			\midrule
			\multirow{2}{*}{P-env-\textcircled{1}} & 6.94 & 5.65 & 5.49 & 5.78 & 6.14 \\
			& {\scriptsize [5.56, 8.32]} & {\scriptsize [4.58, 6.77]} & {\scriptsize [4.45, 6.53]} & {\scriptsize [4.84, 6.73]} & {\scriptsize [5.14, 7.40]} \\
			\multirow{2}{*}{P-env-\textcircled{2}} & 10.99 & 10.00 & 9.80 & 9.93 & 9.91 \\
			& {\scriptsize [6.25, 15.87]} & {\scriptsize [5.66, 14.97]} & {\scriptsize [5.73, 14.12]} & {\scriptsize [6.07, 13.78]} & {\scriptsize [6.01, 13.99]} \\
			\multirow{2}{*}{P-ins-\textcircled{3}} & 5.21 & 5.87 & 5.48 & 5.31 & 5.25 \\
			& {\scriptsize [4.17, 6.30]} & {\scriptsize [3.95, 8.03]} & {\scriptsize [3.71, 7.45]} & {\scriptsize [3.78, 6.97]} & {\scriptsize [3.72, 6.85]} \\
			\multirow{2}{*}{HC-ins-\textcircled{1}} & 57.82 & 483.29 & 162.40 & 66.57 & 58.95 \\
			& {\scriptsize [26.56, 95.06]} & {\scriptsize [432.64, 543.50]} & {\scriptsize [112.11, 222.66]} & {\scriptsize [33.09, 104.80]} & {\scriptsize [27.59, 92.46]} \\
			\multirow{2}{*}{HC-ins-\textcircled{2}} & 59.56 & 547.26 & 188.42 & 55.79 & 48.78 \\
			& {\scriptsize [34.44, 83.70]} & {\scriptsize [517.44, 579.18]} & {\scriptsize [156.92, 223.54]} & {\scriptsize [30.96, 80.45]} & {\scriptsize [29.30, 70.67]} \\
			\multirow{2}{*}{W-ins} & 11.60 & 72.20 & 45.06 & 6.06 & 5.29 \\
			& {\scriptsize [8.71, 15.93]} & {\scriptsize [69.21, 76.50]} & {\scriptsize [41.90, 49.47]} & {\scriptsize [3.62, 10.35]} & {\scriptsize [3.10, 9.12]} \\
			\bottomrule
		\end{tabular}
	}
\end{table}

\begin{table}[!htbp]
	\centering
	{\footnotesize\bfseries Table~\ref{tab:critic distance} (continued): TD3+BC}\par
	\setlength{\tabcolsep}{1.0mm}
	\resizebox{\columnwidth}{!}{%
		\begin{tabular}{lccccc}
			\toprule
			Setting & Rnd.Rew. & Neg.Rew. & TrajDeleter & Finetune & SARAVI(Ours) \\
			\midrule
			\multirow{2}{*}{P-env-\textcircled{1}} & 3.62 & 3.17 & 2.97 & 2.76 & 2.75 \\
			& {\scriptsize [3.41, 3.86]} & {\scriptsize [3.10, 3.24]} & {\scriptsize [2.88, 3.04]} & {\scriptsize [2.67, 2.84]} & {\scriptsize [2.68, 2.83]} \\
			\multirow{2}{*}{P-env-\textcircled{2}} & 9.97 & 5.26 & 6.11 & 7.26 & 6.37 \\
			& {\scriptsize [9.78, 10.14]} & {\scriptsize [5.06, 5.46]} & {\scriptsize [5.91, 6.29]} & {\scriptsize [6.98, 7.50]} & {\scriptsize [6.23, 6.52]} \\
			\multirow{2}{*}{P-ins-\textcircled{3}} & 0.79 & 1.19 & 0.88 & 0.64 & 0.75 \\
			& {\scriptsize [0.76, 0.83]} & {\scriptsize [1.09, 1.27]} & {\scriptsize [0.81, 0.95]} & {\scriptsize [0.61, 0.68]} & {\scriptsize [0.71, 0.79]} \\
			\multirow{2}{*}{Q-env-\textcircled{1}} & 1689.94 & 1677.11 & 1673.25 & 1662.93 & 1648.58 \\
			& {\scriptsize [510.22, 2869.66]} & {\scriptsize [494.90, 2859.31]} & {\scriptsize [491.95, 2854.55]} & {\scriptsize [478.78, 2847.09]} & {\scriptsize [468.27, 2828.89]} \\
			\multirow{2}{*}{Q-env-\textcircled{2}} & 222.26 & 209.02 & 208.79 & 213.21 & 211.36 \\
			& {\scriptsize [158.24, 286.29]} & {\scriptsize [124.63, 293.75]} & {\scriptsize [124.91, 292.69]} & {\scriptsize [124.96, 304.24]} & {\scriptsize [122.48, 303.32]} \\
			\multirow{2}{*}{HC-ins-\textcircled{1}} & 36.31 & 278.51 & 151.21 & 33.84 & 30.44 \\
			& {\scriptsize [21.37, 51.24]} & {\scriptsize [256.59, 297.14]} & {\scriptsize [128.13, 170.94]} & {\scriptsize [21.46, 46.21]} & {\scriptsize [18.40, 41.83]} \\
			\multirow{2}{*}{HC-ins-\textcircled{2}} & 25.14 & 299.67 & 154.20 & 17.10 & 14.76 \\
			& {\scriptsize [13.52, 37.41]} & {\scriptsize [287.37, 313.69]} & {\scriptsize [140.86, 167.84]} & {\scriptsize [8.28, 28.23]} & {\scriptsize [11.21, 18.36]} \\
			\multirow{2}{*}{HO-ins} & 2.25 & 48.16 & 28.03 & 2.12 & 1.95 \\
			& {\scriptsize [1.82, 2.60]} & {\scriptsize [46.24, 49.86]} & {\scriptsize [26.02, 29.62]} & {\scriptsize [1.24, 3.30]} & {\scriptsize [1.28, 2.82]} \\
			\multirow{2}{*}{W-ins} & 5.86 & 42.40 & 23.89 & 2.76 & 2.71 \\
			& {\scriptsize [4.13, 7.43]} & {\scriptsize [40.39, 44.41]} & {\scriptsize [21.85, 25.92]} & {\scriptsize [1.70, 3.77]} & {\scriptsize [2.09, 3.38]} \\
			\bottomrule
		\end{tabular}
	}
\end{table}

\begin{table}[!htbp]
	\centering
	\caption{Policy distance ($\times$ 100) and corresponding confidence intervals.}
	\label{tab:policy distance}
	{\footnotesize\bfseries BCQ}\par
	\setlength{\tabcolsep}{1.0mm}
	\resizebox{\columnwidth}{!}{%
		\begin{tabular}{lccccc}
			\toprule
			Setting & Rnd.Rew. & Neg.Rew. & TrajDeleter & Finetune & SARAVI(Ours) \\
			\midrule
			\multirow{2}{*}{P-env-\textcircled{1}} & 4.71 & 4.49 & 4.47 & 4.32 & 4.09 \\
			& {\scriptsize [3.95, 5.31]} & {\scriptsize [3.76, 5.07]} & {\scriptsize [3.89, 4.94]} & {\scriptsize [3.76, 4.89]} & {\scriptsize [3.59, 4.58]} \\
			\multirow{2}{*}{P-env-\textcircled{2}} & 2.94 & 2.98 & 3.59 & 4.15 & 4.04 \\
			& {\scriptsize [2.09, 3.81]} & {\scriptsize [2.13, 3.74]} & {\scriptsize [2.33, 4.69]} & {\scriptsize [2.99, 5.33]} & {\scriptsize [2.99, 5.12]} \\
			\multirow{2}{*}{P-ins-\textcircled{3}} & 3.39 & 2.37 & 3.20 & 3.01 & 2.92 \\
			& {\scriptsize [3.00, 3.76]} & {\scriptsize [1.82, 2.92]} & {\scriptsize [2.72, 3.87]} & {\scriptsize [2.70, 3.33]} & {\scriptsize [2.48, 3.38]} \\
			\multirow{2}{*}{Q-env-\textcircled{1}} & 22.96 & 24.17 & 23.79 & 23.55 & 23.85 \\
			& {\scriptsize [18.21, 29.31]} & {\scriptsize [18.97, 30.24]} & {\scriptsize [18.68, 30.12]} & {\scriptsize [19.33, 29.28]} & {\scriptsize [18.86, 30.95]} \\
			\multirow{2}{*}{Q-env-\textcircled{2}} & 11.38 & 13.79 & 13.67 & 13.66 & 13.97 \\
			& {\scriptsize [6.36, 16.40]} & {\scriptsize [7.72, 19.69]} & {\scriptsize [8.41, 18.93]} & {\scriptsize [7.61, 18.95]} & {\scriptsize [7.79, 19.73]} \\
			\multirow{2}{*}{HC-ins-\textcircled{1}} & 108.63 & 93.48 & 91.09 & 87.23 & 99.66 \\
			& {\scriptsize [48.47, 195.37]} & {\scriptsize [50.79, 136.17]} & {\scriptsize [43.59, 157.28]} & {\scriptsize [31.05, 180.02]} & {\scriptsize [48.25, 179.27]} \\
			\multirow{2}{*}{HC-ins-\textcircled{2}} & 119.76 & 127.14 & 119.43 & 112.89 & 126.71 \\
			& {\scriptsize [66.41, 189.29]} & {\scriptsize [65.33, 211.77]} & {\scriptsize [39.06, 213.06]} & {\scriptsize [39.71, 193.79]} & {\scriptsize [65.36, 200.28]} \\
			\multirow{2}{*}{HO-ins} & 4.43 & 3.08 & 3.68 & 4.09 & 2.98 \\
			& {\scriptsize [3.87, 5.10]} & {\scriptsize [2.63, 3.53]} & {\scriptsize [3.31, 4.02]} & {\scriptsize [3.59, 4.67]} & {\scriptsize [2.81, 3.14]} \\
			\multirow{2}{*}{W-ins} & 4.08 & 4.14 & 4.62 & 4.22 & 4.32 \\
			& {\scriptsize [3.12, 5.05]} & {\scriptsize [3.27, 5.02]} & {\scriptsize [4.24, 5.00]} & {\scriptsize [3.59, 4.84]} & {\scriptsize [3.47, 5.36]} \\
			\bottomrule
		\end{tabular}
	}
\end{table}

\begin{table}[!htbp]
	\centering
	{\footnotesize\bfseries Table~\ref{tab:policy distance} (continued): BEAR}\par
	\setlength{\tabcolsep}{1.0mm}
	\resizebox{\columnwidth}{!}{%
		\begin{tabular}{lccccc}
			\toprule
			Setting & Rnd.Rew. & Neg.Rew. & TrajDeleter & Finetune & SARAVI(Ours) \\
			\midrule
			\multirow{2}{*}{P-env-\textcircled{1}} & 3.14 & 3.12 & 3.09 & 2.55 & 2.46 \\
			& {\scriptsize [2.85, 3.52]} & {\scriptsize [2.86, 3.51]} & {\scriptsize [2.81, 3.46]} & {\scriptsize [2.28, 2.84]} & {\scriptsize [2.10, 2.82]} \\
			\multirow{2}{*}{P-env-\textcircled{2}} & 14.03 & 14.05 & 13.86 & 13.72 & 13.52 \\
			& {\scriptsize [10.74, 17.17]} & {\scriptsize [10.73, 17.23]} & {\scriptsize [10.63, 17.05]} & {\scriptsize [10.42, 16.90]} & {\scriptsize [10.38, 16.67]} \\
			\multirow{2}{*}{P-ins-\textcircled{3}} & 0.39 & 0.44 & 0.63 & 0.36 & 0.38 \\
			& {\scriptsize [0.37, 0.41]} & {\scriptsize [0.38, 0.51]} & {\scriptsize [0.48, 0.88]} & {\scriptsize [0.33, 0.40]} & {\scriptsize [0.35, 0.41]} \\
			\multirow{2}{*}{HC-ins-\textcircled{1}} & 24.48 & 31.56 & 39.10 & 29.70 & 35.81 \\
			& {\scriptsize [21.17, 27.13]} & {\scriptsize [24.35, 38.86]} & {\scriptsize [29.65, 50.33]} & {\scriptsize [24.89, 34.76]} & {\scriptsize [29.03, 43.39]} \\
			\multirow{2}{*}{HC-ins-\textcircled{2}} & 36.24 & 38.55 & 56.98 & 32.71 & 42.19 \\
			& {\scriptsize [28.09, 44.40]} & {\scriptsize [28.99, 50.45]} & {\scriptsize [37.29, 76.67]} & {\scriptsize [26.38, 38.38]} & {\scriptsize [31.43, 52.95]} \\
			\multirow{2}{*}{W-ins} & 4.14 & 4.04 & 3.97 & 3.99 & 3.99 \\
			& {\scriptsize [3.00, 5.24]} & {\scriptsize [3.52, 4.55]} & {\scriptsize [2.89, 5.02]} & {\scriptsize [2.96, 5.01]} & {\scriptsize [3.00, 4.97]} \\
			\bottomrule
		\end{tabular}
	}
\end{table}

\begin{table}[!htbp]
	\centering
	{\footnotesize\bfseries Table~\ref{tab:policy distance} (continued): CQL}\par
	\setlength{\tabcolsep}{1.0mm}
	\resizebox{\columnwidth}{!}{%
		\begin{tabular}{lccccc}
			\toprule
			Setting & Rnd.Rew. & Neg.Rew. & TrajDeleter & Finetune & SARAVI(Ours) \\
			\midrule
			\multirow{2}{*}{P-env-\textcircled{1}} & 283.78 & 336.54 & 320.56 & 276.84 & 234.43 \\
			& {\scriptsize [257.60, 310.56]} & {\scriptsize [315.47, 364.57]} & {\scriptsize [304.14, 342.52]} & {\scriptsize [259.22, 299.39]} & {\scriptsize [210.62, 262.09]} \\
			\multirow{2}{*}{P-env-\textcircled{2}} & 923.52 & 900.22 & 892.66 & 889.56 & 848.44 \\
			& {\scriptsize [911.91, 935.65]} & {\scriptsize [887.48, 912.97]} & {\scriptsize [877.27, 908.11]} & {\scriptsize [879.23, 899.89]} & {\scriptsize [837.05, 866.15]} \\
			\multirow{2}{*}{P-ins-\textcircled{3}} & 39.39 & 141.51 & 109.21 & 36.11 & 23.34 \\
			& {\scriptsize [33.03, 45.96]} & {\scriptsize [129.75, 152.22]} & {\scriptsize [100.31, 116.84]} & {\scriptsize [25.53, 47.58]} & {\scriptsize [16.80, 30.75]} \\
			\bottomrule
		\end{tabular}
	}
\end{table}

\begin{table}[!htbp]
	\centering
	{\footnotesize\bfseries Table~\ref{tab:policy distance} (continued): IQL}\par
	\setlength{\tabcolsep}{1.0mm}
	\resizebox{\columnwidth}{!}{%
		\begin{tabular}{lccccc}
			\toprule
			Setting & Rnd.Rew. & Neg.Rew. & TrajDeleter & Finetune & SARAVI(Ours) \\
			\midrule
			\multirow{2}{*}{P-env-\textcircled{1}} & 1.76 & 1.72 & 1.51 & 1.43 & 1.43 \\
			& {\scriptsize [1.40, 2.01]} & {\scriptsize [1.45, 1.93]} & {\scriptsize [1.25, 1.77]} & {\scriptsize [1.23, 1.63]} & {\scriptsize [1.11, 1.79]} \\
			\multirow{2}{*}{P-env-\textcircled{2}} & 1.54 & 1.71 & 1.69 & 1.78 & 1.63 \\
			& {\scriptsize [1.34, 1.75]} & {\scriptsize [1.38, 2.05]} & {\scriptsize [1.35, 2.07]} & {\scriptsize [1.44, 2.13]} & {\scriptsize [1.29, 1.96]} \\
			\multirow{2}{*}{P-ins-\textcircled{3}} & 0.62 & 0.69 & 0.69 & 0.66 & 0.68 \\
			& {\scriptsize [0.54, 0.73]} & {\scriptsize [0.59, 0.84]} & {\scriptsize [0.54, 0.93]} & {\scriptsize [0.52, 0.82]} & {\scriptsize [0.58, 0.80]} \\
			\multirow{2}{*}{Q-env-\textcircled{1}} & 22.97 & 22.76 & 20.52 & 20.95 & 20.87 \\
			& {\scriptsize [19.77, 26.09]} & {\scriptsize [20.00, 25.03]} & {\scriptsize [18.50, 22.56]} & {\scriptsize [19.48, 22.84]} & {\scriptsize [17.82, 23.60]} \\
			\multirow{2}{*}{Q-env-\textcircled{2}} & 4.74 & 5.31 & 4.18 & 4.07 & 2.84 \\
			& {\scriptsize [2.98, 7.90]} & {\scriptsize [3.46, 7.59]} & {\scriptsize [3.25, 5.11]} & {\scriptsize [3.10, 5.30]} & {\scriptsize [2.56, 3.21]} \\
			\multirow{2}{*}{HC-ins-\textcircled{1}} & 21.95 & 44.22 & 14.35 & 15.69 & 18.51 \\
			& {\scriptsize [14.54, 31.06]} & {\scriptsize [35.66, 51.34]} & {\scriptsize [13.00, 15.54]} & {\scriptsize [13.55, 17.83]} & {\scriptsize [13.95, 22.71]} \\
			\multirow{2}{*}{HC-ins-\textcircled{2}} & 20.71 & 22.74 & 25.80 & 21.36 & 29.60 \\
			& {\scriptsize [12.66, 30.36]} & {\scriptsize [12.35, 33.29]} & {\scriptsize [14.31, 37.23]} & {\scriptsize [11.88, 31.44]} & {\scriptsize [21.13, 39.02]} \\
			\multirow{2}{*}{HO-ins} & 3.88 & 3.05 & 5.22 & 4.60 & 3.80 \\
			& {\scriptsize [3.49, 4.52]} & {\scriptsize [2.43, 3.62]} & {\scriptsize [4.22, 6.21]} & {\scriptsize [3.65, 5.78]} & {\scriptsize [2.96, 4.75]} \\
			\multirow{2}{*}{W-ins} & 2.66 & 3.02 & 2.57 & 2.78 & 2.58 \\
			& {\scriptsize [2.21, 3.18]} & {\scriptsize [2.47, 3.64]} & {\scriptsize [2.19, 3.04]} & {\scriptsize [2.10, 3.33]} & {\scriptsize [2.21, 3.00]} \\
			\bottomrule
		\end{tabular}
	}
\end{table}

\begin{table}[!htbp]
	\centering
	{\footnotesize\bfseries Table~\ref{tab:policy distance} (continued): PLASP}\par
	\setlength{\tabcolsep}{1.0mm}
	\resizebox{\columnwidth}{!}{%
		\begin{tabular}{lccccc}
			\toprule
			Setting & Rnd.Rew. & Neg.Rew. & TrajDeleter & Finetune & SARAVI(Ours) \\
			\midrule
			\multirow{2}{*}{P-env-\textcircled{1}} & 6.03 & 6.11 & 6.12 & 5.02 & 5.03 \\
			& {\scriptsize [4.13, 7.95]} & {\scriptsize [4.21, 8.03]} & {\scriptsize [4.16, 8.08]} & {\scriptsize [3.29, 6.91]} & {\scriptsize [3.23, 6.84]} \\
			\multirow{2}{*}{P-env-\textcircled{2}} & 4.78 & 4.96 & 4.81 & 4.09 & 3.79 \\
			& {\scriptsize [2.84, 6.96]} & {\scriptsize [3.29, 6.85]} & {\scriptsize [3.08, 6.70]} & {\scriptsize [2.56, 5.63]} & {\scriptsize [2.45, 5.80]} \\
			\multirow{2}{*}{P-ins-\textcircled{3}} & 4.24 & 4.14 & 4.25 & 3.98 & 3.67 \\
			& {\scriptsize [3.90, 4.61]} & {\scriptsize [3.77, 4.50]} & {\scriptsize [3.93, 4.53]} & {\scriptsize [3.56, 4.37]} & {\scriptsize [2.88, 4.25]} \\
			\multirow{2}{*}{HC-ins-\textcircled{1}} & 60.94 & 64.23 & 57.28 & 106.86 & 92.38 \\
			& {\scriptsize [45.16, 79.38]} & {\scriptsize [52.18, 78.18]} & {\scriptsize [41.80, 77.06]} & {\scriptsize [82.27, 124.36]} & {\scriptsize [53.84, 131.13]} \\
			\multirow{2}{*}{HC-ins-\textcircled{2}} & 514.79 & 514.72 & 512.97 & 540.23 & 521.64 \\
			& {\scriptsize [46.79, 1357.34]} & {\scriptsize [50.38, 1355.67]} & {\scriptsize [45.77, 1354.94]} & {\scriptsize [89.87, 1364.11]} & {\scriptsize [49.34, 1369.03]} \\
			\multirow{2}{*}{W-ins} & 7.60 & 7.97 & 7.77 & 7.95 & 7.21 \\
			& {\scriptsize [6.02, 8.95]} & {\scriptsize [5.40, 9.71]} & {\scriptsize [5.99, 8.83]} & {\scriptsize [5.25, 12.70]} & {\scriptsize [5.55, 9.57]} \\
			\bottomrule
		\end{tabular}
	}
\end{table}

\begin{table}[!htbp]
	\centering
	{\footnotesize\bfseries Table~\ref{tab:policy distance} (continued): TD3+BC}\par
	\setlength{\tabcolsep}{1.0mm}
	\resizebox{\columnwidth}{!}{%
		\begin{tabular}{lccccc}
			\toprule
			Setting & Rnd.Rew. & Neg.Rew. & TrajDeleter & Finetune & SARAVI(Ours) \\
			\midrule
			\multirow{2}{*}{P-env-\textcircled{1}} & 1.42 & 1.47 & 1.35 & 1.09 & 0.87 \\
			& {\scriptsize [1.17, 1.62]} & {\scriptsize [1.27, 1.63]} & {\scriptsize [1.15, 1.49]} & {\scriptsize [0.91, 1.24]} & {\scriptsize [0.76, 0.97]} \\
			\multirow{2}{*}{P-env-\textcircled{2}} & 7.80 & 7.82 & 7.91 & 7.86 & 7.67 \\
			& {\scriptsize [6.91, 8.74]} & {\scriptsize [7.03, 8.84]} & {\scriptsize [6.99, 8.91]} & {\scriptsize [7.01, 8.89]} & {\scriptsize [6.67, 8.67]} \\
			\multirow{2}{*}{P-ins-\textcircled{3}} & 0.31 & 0.78 & 0.52 & 0.31 & 0.40 \\
			& {\scriptsize [0.31, 0.32]} & {\scriptsize [0.67, 0.90]} & {\scriptsize [0.49, 0.56]} & {\scriptsize [0.29, 0.33]} & {\scriptsize [0.33, 0.47]} \\
			\multirow{2}{*}{Q-env-\textcircled{1}} & 1380.41 & 1262.14 & 1277.24 & 1201.04 & 1004.14 \\
			& {\scriptsize [405.52, 2355.30]} & {\scriptsize [407.51, 2116.77]} & {\scriptsize [403.18, 2151.30]} & {\scriptsize [374.03, 2028.05]} & {\scriptsize [307.79, 1726.34]} \\
			\multirow{2}{*}{Q-env-\textcircled{2}} & 382.48 & 447.05 & 415.90 & 365.16 & 325.44 \\
			& {\scriptsize [246.98, 517.98]} & {\scriptsize [295.33, 598.77]} & {\scriptsize [283.39, 548.42]} & {\scriptsize [244.21, 486.10]} & {\scriptsize [208.97, 441.91]} \\
			\multirow{2}{*}{HC-ins-\textcircled{1}} & 73.70 & 57.75 & 54.67 & 52.89 & 33.39 \\
			& {\scriptsize [43.85, 102.38]} & {\scriptsize [42.63, 75.80]} & {\scriptsize [30.13, 87.31]} & {\scriptsize [42.56, 63.21]} & {\scriptsize [21.50, 43.03]} \\
			\multirow{2}{*}{HC-ins-\textcircled{2}} & 39.96 & 52.67 & 45.47 & 40.51 & 33.71 \\
			& {\scriptsize [27.59, 52.33]} & {\scriptsize [34.16, 73.96]} & {\scriptsize [32.93, 60.81]} & {\scriptsize [26.46, 57.00]} & {\scriptsize [23.95, 40.96]} \\
			\multirow{2}{*}{HO-ins} & 3.35 & 3.24 & 3.00 & 3.32 & 2.96 \\
			& {\scriptsize [2.41, 4.70]} & {\scriptsize [2.71, 3.85]} & {\scriptsize [2.50, 3.58]} & {\scriptsize [2.16, 4.53]} & {\scriptsize [2.38, 3.63]} \\
			\multirow{2}{*}{W-ins} & 3.23 & 3.18 & 2.88 & 2.77 & 3.18 \\
			& {\scriptsize [2.54, 3.92]} & {\scriptsize [2.13, 4.23]} & {\scriptsize [2.24, 3.43]} & {\scriptsize [1.99, 3.54]} & {\scriptsize [2.45, 3.91]} \\
			\bottomrule
		\end{tabular}
	}
\end{table}

	\end{document}